\documentclass[lettersize,journal]{IEEEtran}
\usepackage{amsmath,amsfonts}

\usepackage{array}
\usepackage[caption=false,font=normalsize,labelfont=sf,textfont=sf]{subfig}
\usepackage{textcomp}
\usepackage{stfloats}
\usepackage{url}
\usepackage{verbatim}
\usepackage{graphicx}
\usepackage{xcolor}
\usepackage{cite}

\usepackage{booktabs}
\usepackage{multirow}

\usepackage{tikz}
\usepackage{bbm}
\usepackage[ruled]{algorithm2e}
\DontPrintSemicolon
\SetKwInOut{Input}{Input}
\SetKwInOut{Output}{Output}
\SetKw{Initialize}{Initialization}
\newtheorem{proposition}{Proposition}
\newtheorem{corollary}{Corollary}

\begin{document}

\title{HP-PLL: Hyperspherical Prototype-Based Partial-Label Learning\\ with Geometry-Induced Concentration Supervision}

\author{
Xiaowen~Yan,
Xiaohui~Zhong,
Kangrui~Ren,
Jiangnan~Li,
Linqing~Huang,~\IEEEmembership{Member,~IEEE,}
Jinfu~Fan,
Min~Gan,~\IEEEmembership{Senior Member,~IEEE,}
C.~L.~Philip~Chen,~\IEEEmembership{Fellow,~IEEE,}%
\IEEEcompsocitemizethanks{
\IEEEcompsocthanksitem
Xiaowen Yan, Xiaohui Zhong, Jiangnan Li, C. L. Philip Chen, Jinfu Fan, and Min Gan are with the College of Computer Science and Technology, Qingdao University, Qingdao 266071, China (e-mail: 2019203437@qdu.edu.cn; zhongxiaohui@qdu.edu.cn; lijiangnan@qdu.edu.cn; philip.chen@ieee.org; fan\_jinfu@163.com; aganminn@aliyun.com). Jinfu Fan is the corresponding author. Kangrui Ren is with the Department of Control Science and Engineering, Tongji University, Shanghai 201804, China (e-mail: 2310213@tongji.edu.cn). Linqing Huang is with the School of Electronic Information and Electrical Engineering, Shanghai Jiao Tong University, Shanghai 200240, China (e-mail: huanglinqing95@gmail.com).
}
}


\maketitle

\begin{abstract}
In \textit{partial label learning} (PLL), each instance is associated with a candidate label set containing the unknown ground-truth label. A key challenge is ambiguity-aware control of posterior sharpness, since instances with different ambiguity levels should not be assigned posteriors with the same degree of concentration. Existing methods mainly rely on label refinement and confidence updating, but lack an explicit mechanism to regulate prediction sharpness according to candidate structure. In this work, we propose a hyperspherical prototype-based PLL framework that models candidate ambiguity from prototype geometry. We normalize features and class prototypes onto the unit hypersphere and build a von Mises–Fisher-inspired classifier with an instance-wise concentration parameter to adaptively control posterior sharpness. We further characterize candidate ambiguity through the coherence of candidate prototype directions and derive a geometry-induced concentration signal to supervise its learning. By explicitly coupling prediction sharpness with candidate geometry, the proposed method enables geometry-aware disambiguation beyond conventional label-space refinement. Experiments on real-world and synthesized benchmark datasets demonstrate stable and competitive performance, including the best results in 14 out of 15 synthesized ambiguity settings.
\end{abstract}


\section{Introduction}

Partial label learning (PLL) studies the weakly supervised setting where each training instance is annotated with a candidate label set containing the unknown ground-truth label~\cite{cour2011learning, zhang2015solving}. 
This learning paradigm naturally arises when accurate annotation is expensive or unreliable, such as web-supervised visual recognition, ambiguous human annotation, and noisy label collection scenarios~\cite{cour2011learning,zhang2015solving}. 
The central challenge of PLL is to resolve candidate ambiguity and identify the true label for each instance.

Existing PLL methods have made substantial progress from different perspectives. 
Early studies mainly focused on instance-based disambiguation and statistically grounded risk formulations~\cite{zhang2015solving,feng2020provably}, while more recent deep approaches progressively refine soft labels, identify confident pseudo labels, or exploit prototype interactions in the learned feature space~\cite{lv2020progressive,wang2021pico,tian2024crosel}. { Recent analyses further suggest that, beyond architecture choices alone,
the effectiveness of modern PLL algorithms largely depends on how
reliably they handle candidate ambiguity during
training~\cite{lv2024makes}.} This observation highlights that the key difficulty of PLL is not merely to build stronger classifiers, but to design more faithful ambiguity-handling mechanisms.

Recent studies have further extended PLL research beyond conventional
candidate-confidence refinement. WSC progressively refines inter-instance
semantic relations for weakly supervised contrastive learning~\cite{pmlr-v267-zhou25ab}. Other recent directions include conformal prediction with coverage guarantees under standard conformal assumptions~\cite{gong2025conformal}, semantic feature enhancement~\cite{Mei_Zhang_Fan_Jia_Chen_Li_2026}, constrained semi-supervised clustering for candidate-label disambiguation~\cite{liu2026partial}, and
evidential uncertainty modeling~\cite{fan2026evidential}. These studies improve PLL reliability through inter-instance structural relations, prediction-set construction, semantic feature recovery, clustering constraints, or evidential uncertainty quantification. However, they do not explicitly investigate how the geometric coherence of candidate class prototypes should determine instance-wise posterior concentration. HP-PLL addresses this complementary problem by converting candidate prototype coherence into an instance-wise target concentration, thereby establishing an explicit geometry-to-concentration learning path.

Most existing PLL methods primarily address ambiguity through label-space operations, such as confidence update, pseudo-label refinement, or candidate selection~\cite{lv2020progressive,wang2021pico,tian2024crosel}. 
While these strategies help determine \emph{which} candidate label should be favored, they still lack an explicit mechanism that specifies \emph{how sharply} the model should commit to that decision under different levels of candidate set coherence in representation space. Here, posterior sharpness refers to the degree to which predictive
probability mass is concentrated on a small subset of classes. A sharper
posterior generally exhibits a larger peak probability and lower entropy.
Posterior sharpness describes the shape of the predictive distribution
rather than its correctness or calibration, and becomes overconfidence only
when such concentration is not justified by reliable evidence. This limitation matters because partially labeled instances are not equally ambiguous, as some candidate labels are already geometrically consistent in the learned feature space, while others remain strongly conflicted.
Without an explicit geometry-to-sharpness coupling, the model may produce overly sharp posteriors for highly ambiguous instances or overly smooth predictions for instances whose candidate labels are already well aligned, making disambiguation less reliable under severe ambiguity.

This motivates us to revisit PLL from a hyperspherical perspective. 
When both features and class representations are normalized, candidate labels correspond not merely to discrete class indices, but to candidate directions on the unit hypersphere. 
From this perspective, candidate ambiguity can be interpreted as \emph{directional ambiguity}, in the sense that candidate directions concentrated around a dominant orientation indicate lower ambiguity and thus support a sharper posterior, whereas widely dispersed directions indicate higher ambiguity and therefore call for a smoother posterior.
This geometric cue is difficult to express through unconstrained Euclidean logits alone, but can be explicitly characterized on the hypersphere.

\IEEEpubidadjcol
Based on this view, we propose a hyperspherical prototype-based PLL framework. 
Specifically, we normalize both instance features and class prototypes onto the unit hypersphere and build a von Mises–Fisher (vMF)-inspired discriminative classifier equipped with an instance-wise concentration parameter. 
Unlike fixed-sharpness classifiers, this design allows prediction sharpness to vary across instances, which is particularly suitable for the heterogeneous ambiguity patterns in PLL. 
More importantly, we derive a geometry-induced concentration signal directly from the candidate set itself. 
For each instance, we aggregate its candidate prototypes into a mixture direction and use the corresponding resultant length to quantify how strongly the candidate directions concentrate around a dominant orientation. 
This design is motivated by directional statistics, where resultant length is a canonical measure of directional concentration on the hypersphere~\cite{banerjee2005clustering}, and by vMF-inspired classification, where concentration controls predictive sharpness~\cite{scott2021mises}. 
We then use this geometry-induced concentration signal to guide the instance-wise concentration parameter, so that posterior sharpness is informed by candidate set geometry rather than determined solely by feature similarity.

Our method departs from prior PLL approaches in one key aspect. 
Instead of only refining candidate-label probabilities, HP-PLL explicitly
models the appropriate posterior sharpness according to the geometric
consistency of candidate directions. This establishes a direct mechanism
that links candidate ambiguity to posterior sharpness control through
candidate prototype geometry.

Our main contributions are summarized as follows.
\begin{itemize}
    \item We reformulate partial-label ambiguity from a directional perspective by interpreting candidate labels as candidate directions on the unit hypersphere, rather than only as elements of a discrete candidate set.
    \item We propose a geometry-aware concentration mechanism for PLL, which combines a hyperspherical classifier equipped with an instance-wise concentration parameter and a geometry-induced concentration signal derived from candidate prototype mixtures to control posterior sharpness.
    \item We show that explicitly linking posterior sharpness to candidate set coherence yields a more structure-aware disambiguation strategy and improves robustness under highly ambiguous supervision.
\end{itemize}

\section{Related Work}

\subsection{Partial Label Learning}

\textit{Partial label learning} studies the setting where each training instance is associated with a candidate label set containing the unknown ground-truth label~\cite{cour2011learning,zhang2015solving}. 
{ Representative PLL studies have explored statistically grounded risk
formulations, leveraged loss functions, and disambiguation-free learning
strategies~\cite{feng2020provably,wen2021leveraged,
zhang2017disambiguation}. Deep PLL methods further developed self-training
and progressive identification mechanisms, such as PRODEN and
self-guided retraining~\cite{lv2020progressive,feng2019partial}.
} Recent methods increasingly emphasize representation learning and more effective disambiguation strategies, including class-activation-based identification, contrastive prototype learning, discrimination augmentation, label influence modeling, and consistency regularization~\cite{zhang2021exploiting,wang2021pico,wang2022partial,gong2022partial,wu2022revisiting,fan2021partial}.
{Related studies further explore graph-based disambiguation correction~\cite{fan2022partial}, mutual-information-based representation learning~\cite{feng2025partial}, and correlation-aware suppression of false-positive candidate labels under partial multi-label supervision~\cite{zhong2025correlation}.} Beyond the standard instance-independent setting, recent studies have also investigated instance-dependent or unreliable partial-label scenarios through progressive purification, reliable knowledge distillation, dissimilarity propagation, and refinement-disambiguation fusion~\cite{xu2023progressive,wu2024distilling,jia2023partial,qiao2023fredis,xu2024variational}. 
{ More recent analyses have revisited the underlying design principles of PLL, suggesting that the effectiveness of PLL methods depends heavily on how candidate ambiguity is represented and handled during training~\cite{lv2024makes}.
}

{
Recent PLL studies have explored complementary strategies for learning
under ambiguous supervision. WSC~\cite{pmlr-v267-zhou25ab} addresses
unreliable semantic relations induced by imprecise labels by progressively
refining inter-instance similarities for weakly supervised contrastive
learning. SAFE~\cite{Mei_Zhang_Fan_Jia_Chen_Li_2026} targets insufficient
semantic information in observed features and recovers missing semantics
under dynamic feature- and label-space structures. PLOD~\cite{liu2026partial} addresses the separation between
feature-space structure and candidate-label supervision by formulating
disambiguation as a constrained clustering problem. From the perspective of prediction reliability, CP-PLL~\cite{gong2025conformal} addresses the limitation that classification accuracy alone cannot fully characterize predictive uncertainty. Rather than introducing a standalone classifier for improving recognition accuracy, it provides a model-agnostic conformal framework on top of an existing PLL predictor and constructs set-valued predictions with coverage guarantees under standard conformal assumptions. ED-PLL~\cite{fan2026evidential}, in contrast, explicitly models the uncertainty and credibility of candidate-label disambiguation through evidential outputs. LS-PLL~\cite{3692070.3692704} further studies the effect of softened supervision on deep PLL training.

These methods differ from HP-PLL in both problem focus and mechanism.
WSC models inter-instance semantic relations, SAFE reconstructs semantic
features, and PLOD resolves ambiguity through constrained cluster
assignments. CP-PLL performs model-agnostic uncertainty
quantification for an existing PLL predictor through coverage-guaranteed
prediction sets, whereas ED-PLL estimates evidence-based disambiguation
uncertainty. HP-PLL instead modifies the learning process itself by
characterizing candidate ambiguity through the directional coherence of
class prototypes on the hypersphere and converting this geometry into an
instance-wise target concentration for posterior sharpness control and
prototype adaptation.
}

\subsection{Hyperspherical Representation Learning}

Normalized representation learning on the unit hypersphere has become a standard paradigm in metric learning and visual recognition, where angular similarity and geodesic separation are often more meaningful than unconstrained Euclidean logits. 
A series of representative works, including SphereFace, CosFace, and ArcFace, show that hyperspherical classification admits a clear geometric interpretation and can substantially improve feature discrimination through angular-margin design~\cite{liu2017sphereface,wang2018cosface,deng2019arcface}. 
More generally, recent studies have examined structured representations
from complementary perspectives, including geometric properties of normalized
embeddings~\cite{wang2020understanding}, vision-language priors for long-tailed
multi-label recognition~\cite{tang2025unleashing}, concept-subspace
representations in in-context learning~\cite{tang2026context}, and
compositional or multi-prototype representations for weakly supervised visual
recognition~\cite{su2023weakly}. {Spherical representation learning has also been explored for zero-shot visual recognition~\cite{shen2021spherical}, while category prototype compositional learning has been used to model structured category relationships in multi-label recognition~\cite{zhou2021multi}. Unlike these works, HP-PLL uses the directional geometry among candidate class prototypes to characterize candidate-set coherence and regulate instance-wise posterior concentration under partial-label ambiguity.}

\subsection{Directional Statistics and vMF-inspired Modeling}

Directional statistics provides a principled probabilistic framework for data on the unit hypersphere. 
In this literature, the vMF distribution is one of the most fundamental models for directional data, and resultant length is a canonical quantity for measuring directional concentration~\cite{mardia2009directional,banerjee2005clustering}. 
Classical and modern studies further establish practical connections between resultant length and concentration estimation, which makes it possible to map geometric coherence into concentration-like quantities~\cite{sra2012short}. 
Recent supervised learning studies also show that vMF classification provides an interpretable connection between angular similarity, predictive concentration, and hyperspherical embedding geometry~\cite{scott2021mises}. 
Our method is related to this line in that we introduce an instance-wise concentration parameter in hyperspherical classification. 
The key distinction is that we do not treat concentration as a generic scaling variable. Instead, we derive a geometry-induced concentration signal directly from candidate prototype mixtures and use it to guide ambiguity-aware sharpness control in PLL.

\subsection{Uncertainty-Aware Confidence Control}

Prediction confidence and uncertainty estimation have been widely studied in modern deep learning, especially in the context of calibration and probabilistic prediction. 
It has been shown that modern neural networks are often poorly calibrated and may produce overconfident predictions even when the underlying evidence is unreliable~\cite{guo2017calibration,minderer2021revisiting}. 
Related studies further distinguish different forms of predictive uncertainty and develop evidential or trainable calibration mechanisms to better align confidence with reliability~\cite{kendall2017uncertainties,sensoy2018evidential,kumar2018trainable}. Calibration-aware disambiguation has also been explored under multi-instance partial-label supervision through a plug-and-play loss that jointly improves classification and calibration~\cite{tang2026calibratable}. Related weakly supervised visual recognition studies also suggest that calibrating indirect supervisory signals is important for improving prediction reliability under incomplete annotation~\cite{wang2024class}. 
These works suggest that prediction sharpness should reflect the reliability of available evidence rather than arise as an uncontrolled byproduct of the classifier. This issue is particularly important in PLL, where instances can exhibit substantially different ambiguity levels. 
Most existing PLL methods mainly focus on identifying which candidate label should be favored, while paying much less attention to how concentrated the posterior distribution should be under different candidate set structures. 
HP-PLL is related to uncertainty-aware prediction but differs in that the sharpness control signal is derived from candidate set geometry on the hypersphere rather than generic post-hoc calibration or confidence heuristics.

\begin{figure*}[t]
  \centering
  \includegraphics[width=\textwidth]{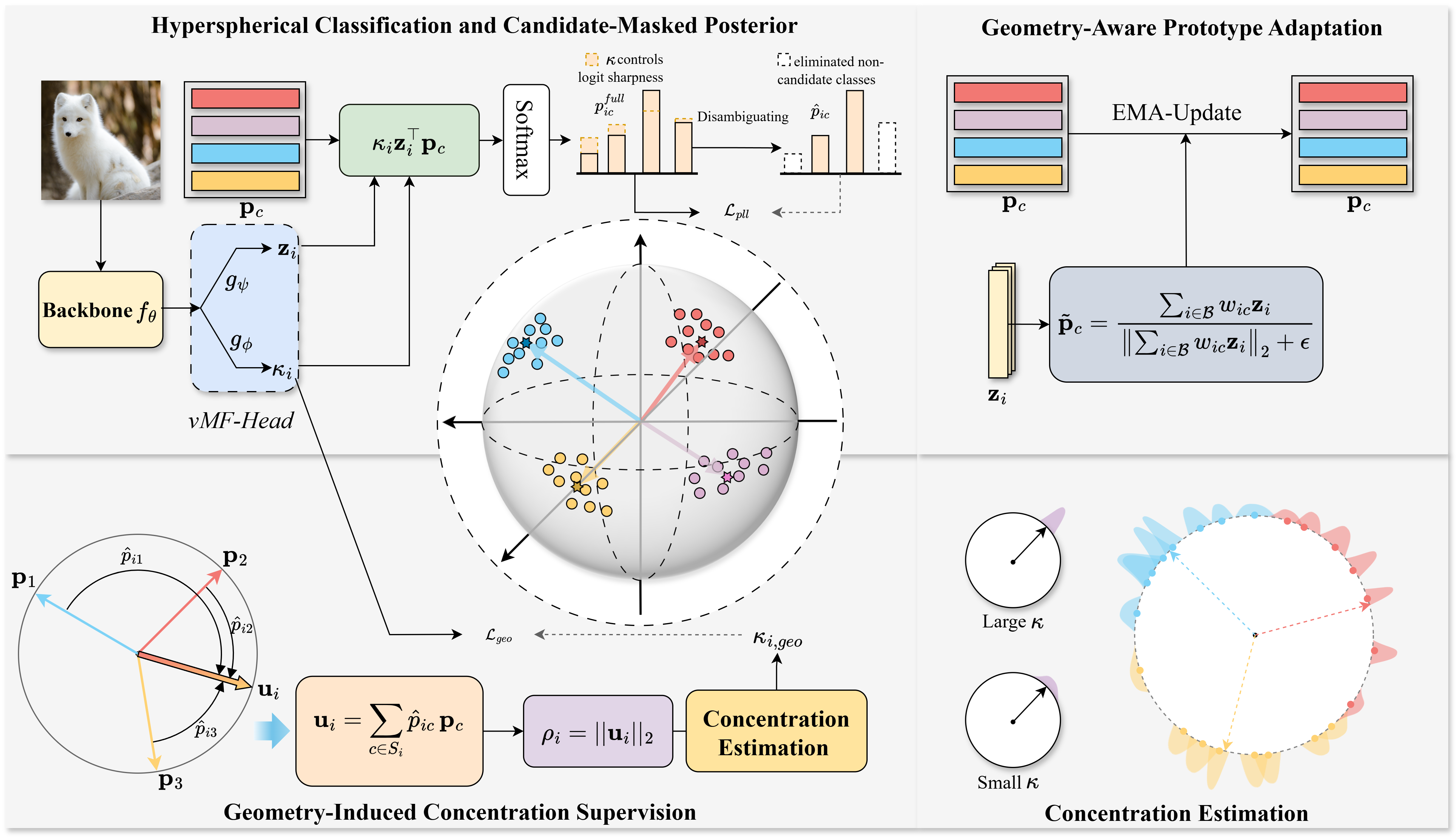}
  \caption{HP-PLL model architecture.}
  \label{fig:HP-PLL}
\end{figure*}

\section{Method}

We propose a hyperspherical prototype-based framework for PLL that characterizes candidate ambiguity through prototype geometry and uses this information to regulate posterior sharpness and prototype adaptation. As illustrated in Fig.~\ref{fig:HP-PLL}, the framework integrates hyperspherical classification with a candidate-masked posterior, geometry-induced
concentration supervision, and geometry-aware prototype adaptation.
\subsection{Problem Setup}

Let $\mathcal{X}\subseteq \mathbb{R}^{m}$ denote the input space and $\mathcal{Y}=\{1,\dots,C\}$ denote the label space with $C$ classes. In PLL, the training set is given by
\begin{equation}
\mathcal{D}=\{(\mathbf{x}_i,S_i)\}_{i=1}^{N},
\end{equation}
where $\mathbf{x}_i\in\mathcal{X}$ is the $i$-th training instance and $S_i\subseteq\mathcal{Y}$ is its candidate label set, which is assumed to contain the unknown ground-truth label $y_i\in S_i$. For image data, $\mathbf{x}_i$ can be written as
$\mathbf{x}_i\in\mathbb{R}^{H\times W\times C_{\mathrm{in}}}$, where
$H$, $W$, and $C_{\mathrm{in}}$ denote the height, width, and number of
input channels, respectively.

Equivalently, each candidate set can be represented by a binary indicator vector $\tilde{\mathbf{y}}_i\in\{0,1\}^{C}$, where $\tilde y_{ic}=1$ indicates that class $c$ is included in $S_i$, and $\tilde y_{ic}=0$ otherwise. The goal of PLL is to learn a classifier that can correctly identify the true label from the ambiguous candidate set while reducing the interference of false-positive candidate labels.

In this work, we consider a hyperspherical prototype-based formulation for PLL. Specifically, each instance is mapped to a feature representation in $\mathbb{R}^{d}$ and normalized onto the unit hypersphere
\begin{equation}
\mathbb{S}^{d-1}=\{\mathbf{z}\in\mathbb{R}^{d}:\|\mathbf{z}\|_2=1\}.
\end{equation}
Meanwhile, each class $c\in\mathcal{Y}$ is associated with an adaptive
class prototype $\mathbf{p}_c\in\mathbb{S}^{d-1}$. Under this formulation, each candidate label corresponds not only to a discrete class index, but also to a candidate direction in the representation space.

This perspective is particularly suitable for PLL, since the ambiguity of a candidate set is related not only to how many labels it contains, but also to how the corresponding candidate directions are geometrically organized. Therefore, beyond candidate membership itself, the geometric structure of candidate prototypes provides an additional cue for ambiguity-aware disambiguation.

\subsection{Hyperspherical Classification and Candidate-Masked Posterior}

Given an instance $\mathbf{x}_i$, we first extract a visual representation using a backbone network $f_\theta(\cdot)$ and a projection head $g_\psi(\cdot)$,
\begin{equation}
\mathbf{h}_i = g_\psi(f_\theta(\mathbf{x}_i)) \in \mathbb{R}^{d}.
\end{equation}
We then normalize the representation onto the unit hypersphere,
\begin{equation}
\mathbf{z}_i = \frac{\mathbf{h}_i}{\|\mathbf{h}_i\|_2} \in \mathbb{S}^{d-1}.
\end{equation}

To allow different instances to exhibit different posterior sharpness, we predict a positive instance-wise concentration parameter
\begin{equation}
\kappa_i = \mathrm{softplus}(g_\phi(\mathbf{h}_i)),
\label{eq:k}
\end{equation}
where $g_\phi(\cdot)$ is a lightweight predictor and $\mathrm{softplus}(\cdot)$ ensures $\kappa_i>0$. Based on the normalized feature $\mathbf{z}_i$, the class score of instance $\mathbf{x}_i$ for class $c$ is defined as
\begin{equation}
s_{ic}=\kappa_i\, \mathbf{z}_i^\top \mathbf{p}_c.
\label{eq:score}
\end{equation}
Although both $\mathbf{z}_i$ and $\kappa_i$ are derived from
$\mathbf{h}_i$, they play distinct roles. The unit vector $\mathbf{z}_i$
determines class-dependent directional compatibility through
$\mathbf{z}_i^\top\mathbf{p}_c$, whereas the positive scalar $\kappa_i$
preserves the class ranking and controls the separation of the logits and
thus posterior sharpness. Its ambiguity-aware meaning is not assumed from
$\mathbf{h}_i$ alone, but is induced during training by the
geometry-derived supervision described below. Using the resulting class scores, we define the full posterior over all classes as
\begin{equation}
p^{\mathrm{full}}_{ic}
=
\frac{\exp(s_{ic})}
{\sum_{j=1}^{C}\exp(s_{ij})}.
\label{eq:fullposterior}
\end{equation}

Since the ground-truth label is guaranteed to lie in the candidate set $S_i$, we further define the candidate-masked posterior
\begin{equation}
\hat p_{ic}
=
\frac{\mathbb{I}[c\in S_i]\exp(s_{ic})}
{\sum_{j\in S_i}\exp(s_{ij})}.
\label{eq:maskedposterior}
\end{equation}
The posterior $\hat p_{ic}$ serves as the current ambiguity-aware prediction of the classifier. It not only characterizes the relative preference among candidate labels, but also provides the basic signal used by the subsequent geometry supervision and prototype adaptation modules.

\subsection{Geometry-Induced Concentration Supervision}

Although $\kappa_i$ directly controls posterior concentration, learning it only through the classification objective would not ensure that it reflects candidate-label ambiguity. To establish this ambiguity-aware interpretation, we derive a geometry-induced target concentration directly from the current candidate prototype configuration.

{
Specifically, we use the current candidate-masked posterior
$\hat{\mathbf{p}}_i \in \Delta(S_i)$, where $\Delta(S_i)$ denotes the
probability simplex supported on the candidate label set $S_i$:
\begin{equation}
\Delta(S_i)=
\left\{
\boldsymbol{\alpha}\in\mathbb{R}^{C}\,\middle|\,
\begin{array}{l}
\alpha_c\geq 0,\quad \sum_{c=1}^{C}\alpha_c=1,\\
\alpha_c=0,\quad c\notin S_i
\end{array}
\right\}.
\label{eq:candidate_simplex}
\end{equation}
Here, $\boldsymbol{\alpha}=[\alpha_1,\ldots,\alpha_C]^\top$ denotes an
arbitrary probability vector whose probability mass is supported on
$S_i$. It is introduced only to define the set $\Delta(S_i)$ and is not
an additional learnable parameter. Therefore, the candidate-masked
posterior $\hat{\mathbf{p}}_i$ is a specific element of $\Delta(S_i)$.

Based on this candidate-masked posterior, we construct a candidate
prototype mixture}

\begin{equation}
\mathbf{u}_i = \sum_{c\in S_i}\hat p_{ic}\,\mathbf{p}_c,
\label{eq:mixture}
\end{equation}
and define its resultant length
\begin{equation}
\rho_i=\|\mathbf{u}_i\|_2 \in [0,1].
\label{eq:rho}
\end{equation}
The quantity $\rho_i$ measures how strongly the candidate directions concentrate around a dominant orientation. A larger resultant length indicates lower directional ambiguity, while a smaller one implies stronger conflict among candidate labels.

Since raw resultant length is also influenced by the candidate set size, we further apply a size-aware calibration,
\begin{equation}
\bar\rho_i
=
\operatorname{clip}
\left(
\frac{\rho_i-\rho_0(|S_i|)}
{1-\rho_0(|S_i|)},
0,1
\right),
\label{eq:rhocalib}
\end{equation}
where $\rho_0(s)$ denotes a size-dependent baseline computed once after warm-up by averaging the resultant lengths of instances with candidate size $s$ under uniform candidate weights,
\begin{equation}
\rho_0(s)
=
\frac{1}{|\mathcal{I}_s|}
\sum_{i\in\mathcal{I}_s}
\left\|
\sum_{c\in S_i}\frac{1}{s}\mathbf{p}_c^{\mathrm{warm}}
\right\|_2,
\qquad
\mathcal{I}_s=\{i \mid |S_i|=s\}.
\label{eq:rho0}
\end{equation}
Here, $\mathbf{p}_c^{\mathrm{warm}}$ denotes the prototype snapshot obtained at the end of the warm-up stage. This normalization is introduced to reduce the size-dependent bias of resultant length, rather than to estimate an exact population concentration.

Motivated by the monotonic relation between resultant length and vMF concentration, we convert the calibrated coherence $\bar\rho_i$ into a geometry-induced target concentration,
\begin{equation}
\kappa_{i,\mathrm{geo}}
\approx
\frac{d\bar\rho_i-\bar\rho_i^{3}}
{1-\bar\rho_i^{2}+\epsilon}.
\label{eq:kgeo}
\end{equation}
Here, $\kappa_{i,\mathrm{geo}}$ is used as a geometry-induced target concentration rather than an exact statistical estimate.

We then directly supervise the learned instance-wise concentration parameter by
\begin{equation}
\mathcal{L}_{\mathrm{geo}}
=
\frac{1}{|\mathcal{B}|}
\sum_{i\in\mathcal{B}}
\left(
\kappa_i-\operatorname{stopgrad}(\kappa_{i,\mathrm{geo}})
\right)^2,
\label{eq:Lgeo}
\end{equation}
where $\mathcal{B}$ denotes the current mini-batch. This term provides an explicit geometry-to-concentration learning path. Candidate set coherence is first converted into a geometry-induced target concentration, and the predicted instance-wise concentration parameter is then optimized to stay consistent with it.

\subsection{Geometry-Aware Prototype Adaptation}

Besides supervising the instance-wise concentration parameter, candidate geometry is also used to regulate the contribution of each instance to prototype adaptation. Instances with more coherent candidate directions provide more reliable evidence for prototype refinement and are therefore assigned larger update weights, whereas highly conflicted candidate sets are down-weighted to reduce prototype contamination.

To this end, we define a geometry-aware update factor
\begin{equation}
r_i = a + (1-a)\bar\rho_i,
\label{eq:ri}
\end{equation}
where $a\in(0,1)$ is a small base coefficient that prevents low-coherence instances from being completely discarded. For class $c$, the prototype update weight of instance $\mathbf{x}_i$ is defined as
\begin{equation}
w_{ic} = r_i \hat p_{ic}.
\label{eq:wic}
\end{equation}
Here, $\hat p_{ic}$ determines the class-specific support of instance
$\mathbf{x}_i$, while $r_i$ controls its contribution to prototype adaptation
according to candidate-set coherence.

For each class $c$, we compute a batch prototype estimate
\begin{equation}
\tilde{\mathbf{p}}_c
=
\frac{\sum_{i\in\mathcal{B}} w_{ic}\mathbf{z}_i}
{\left\|\sum_{i\in\mathcal{B}} w_{ic}\mathbf{z}_i\right\|_2 + \epsilon},
\label{eq:batchproto}
\end{equation}
and update the class prototype by exponential moving average (EMA),
\begin{equation}
\mathbf{p}_c \leftarrow
\frac{\mu \mathbf{p}_c + (1-\mu)\tilde{\mathbf{p}}_c}
{\left\|\mu \mathbf{p}_c + (1-\mu)\tilde{\mathbf{p}}_c\right\|_2 + \epsilon},
\label{eq:protoupdate}
\end{equation}
where $\mu\in[0,1)$ is the momentum coefficient.

\subsection{Training Objective and Inference}
Our training objective consists of the PLL classification loss and the explicit concentration supervision loss. 
Following common practice in PLL, we maintain a soft target distribution $\mathbf{q}_i \in \Delta(S_i)$ for each training instance and use it to supervise the current candidate-masked posterior. The PLL classification loss is defined as
\begin{equation}
\mathcal{L}_{\mathrm{pll}}
=
-\frac{1}{|\mathcal{B}|}
\sum_{i\in\mathcal{B}}
\sum_{c\in S_i}
q_{ic}\log \hat p_{ic}.
\label{eq:Lpll}
\end{equation}
The total loss is
\begin{equation}
\mathcal{L}
=
\mathcal{L}_{\mathrm{pll}}
+
\lambda_{\mathrm{geo}}\mathcal{L}_{\mathrm{geo}},
\label{eq:Ltotal}
\end{equation}
where $\lambda_{\mathrm{geo}}$ balances the geometry-induced concentration supervision.

Training is performed in two stages. During warm-up, we optimize the hyperspherical classifier while continuously updating the class
prototypes by EMA using the current candidate-masked soft predictions. The geometry-induced supervision terms are disabled during this stage. At the end of warm-up, we save the prototype snapshot and estimate the size-dependent baseline $\rho_0(\cdot)$. After warm-up, the geometry-induced concentration supervision and geometry-aware prototype weighting are activated, while EMA prototype updating continues throughout training. Meanwhile, the soft target distribution is progressively refined by the current candidate-masked posterior within the candidate set.

At inference time, candidate sets are unavailable. The trained concentration head directly predicts $\kappa_i$ from $\mathbf{h}_i$, allowing the full posterior to retain instance-specific sharpness without requiring candidate-label information. The predicted label is then obtained by
\begin{equation}
\hat y_i = \arg\max_{c\in\mathcal{Y}} p_{ic}^{\mathrm{full}}.
\end{equation}

\begin{algorithm}[!t]
\caption{HP-PLL Training Procedure}
\label{alg:framework_hppll}
\Input{Training set $\mathcal{D}=\{(\mathbf{x}_i,S_i)\}_{i=1}^{N}$, backbone $f_\theta$, projection head $g_\psi$, concentration head $g_\phi$, warm-up epoch $T_w$, training epochs $T$}
\Output{Trained backbone $f_\theta$, projection head $g_\psi$, concentration head $g_\phi$, and class prototypes $\{\mathbf{p}_c\}_{c=1}^{C}$}
\Initialize\;
Initialize class prototypes $\{\mathbf{p}_c\}_{c=1}^{C}$\;
Initialize soft target distributions $\{\mathbf{q}_i\}_{i=1}^{N}$ by
$q_{ic}=1/|S_i|$ for $c\in S_i$, and $q_{ic}=0$ for $c\notin S_i$\;

\For{epoch $=1$ \KwTo $T$}{
    \For{each mini-batch $\mathcal{B}$}{
        Compute embeddings $\mathbf{z}_i$ and concentration parameters $\kappa_i$\;
        Compute class scores $s_{ic}$, full posterior $p_{ic}^{\mathrm{full}}$, and candidate-masked posterior $\hat p_{ic}$\;
        Compute PLL loss $\mathcal{L}_{\mathrm{pll}}$ using current targets $\mathbf{q}_i$\;

        \If{epoch $> T_w$}{
        Construct prototype mixtures $\mathbf{u}_i$ and compute
        $\rho_i$, $\bar\rho_i$, and $\kappa_{i,\mathrm{geo}}$\;
        Compute concentration supervision loss $\mathcal{L}_{\mathrm{geo}}$\;
        Update class prototypes $\mathbf{p}_c$ by EMA using
        geometry-aware update weights $w_{ic}$\;
    }
    \Else{
        Set $\mathcal{L}_{\mathrm{geo}}=0$\;
        Update class prototypes $\mathbf{p}_c$ by EMA using the current
        candidate-masked soft predictions\;
    }

        Optimize $\mathcal{L}=\mathcal{L}_{\mathrm{pll}}+\lambda_{\mathrm{geo}}\mathcal{L}_{\mathrm{geo}}$\;
    }

    \If{epoch $= T_w$}{
        Save warm-up prototypes $\mathbf{p}_c^{\mathrm{warm}}$\;
        Estimate size-dependent baseline $\rho_0(\cdot)$\;
    }

    Update soft target distributions $\mathbf{q}_i$ by the current candidate-masked posterior $\hat{\mathbf{p}}_i$, while keeping $q_{ic}=0$ for $c\notin S_i$\;
}
\end{algorithm}

\section{Experiments}
\subsection{Experimental Setup}

\subsubsection{Real-World PLL Datasets}

To comprehensively evaluate the performance of the proposed HP-PLL method, we employ five widely used real-world partial-label datasets, including Lost~\cite{cour2011learning}, BirdSong~\cite{briggs2012rank}, Soccer Player~\cite{zeng2013learning}, MSRCv2~\cite{liu2012conditional}, and Yahoo! News~\cite{guillaumin2010multiple}. These datasets cover diverse application scenarios and provide naturally ambiguous supervision, which is important for evaluating the practical effectiveness of PLL methods. Following the common protocol in PLL studies, we conduct five-fold cross-validation on these datasets and report the average classification accuracy together with the standard deviation over the five folds. Since these datasets are provided as processed feature vectors rather than raw images, all compared methods are evaluated using the same input features, candidate-label information, data folds, and evaluation metric. For deep methods re-implemented in our framework, we adopt the same multilayer perceptron (MLP) classifier whenever applicable. For SAFE and PLOD on these feature-based benchmarks, we follow their original model architectures and optimization procedures, since replacing them with a unified MLP classifier would fundamentally alter their learning mechanisms.

\subsubsection{Synthesized PLL Datasets}

To further assess the effectiveness of HP-PLL under controlled ambiguity
levels, we conduct experiments on five commonly used benchmark datasets,
including MNIST~\cite{lecun2002gradient},
Kuzushiji-MNIST~\cite{clanuwat2018deep},
CIFAR-10~\cite{krizhevsky2009learning},
Fashion-MNIST~\cite{xiao2017fashion}, and
CIFAR-100~\cite{krizhevsky2009learning}.
The partial-label datasets are constructed following the standard synthesis procedure in PLL~\cite{lv2020progressive}, where the ground-truth label is always included in the candidate label set and each incorrect label is independently added with probability $q$. If no incorrect label is selected, one incorrect label is randomly added to ensure that every training instance is partially labeled. Larger values of $q$ lead to higher candidate ambiguity and therefore increase the difficulty of disambiguation. We use $q\in\{0.1,0.3,0.5\}$ for MNIST, Kuzushiji-MNIST,
Fashion-MNIST, and CIFAR-10, and
$q\in\{0.01,0.05,0.1\}$ for CIFAR-100. For each dataset and ambiguity level, all compared methods use the same generated candidate-label matrix, official training/test split, preprocessing procedure, and evaluation metric. All image-based methods use the same ResNet18 backbone to ensure a consistent feature extraction setting.

\subsubsection{Implementation Details}

Our implementation is based on PyTorch~\cite{paszke2019pytorch}, and all
experiments are conducted on an NVIDIA GeForce RTX 4090 GPU. We train
HP-PLL for 500 epochs with a batch size of 256 using stochastic gradient
descent (SGD) with momentum 0.9. Class prototypes are updated by
exponential moving average throughout training. During the first
$T_w=10$ warm-up epochs, prototype updates use the current
candidate-masked soft predictions while geometry-induced concentration
supervision is disabled. After warm-up, $\rho_0(\cdot)$ is estimated,
and geometry-induced concentration supervision and geometry-aware
prototype weighting are activated. The concentration parameter is
predicted by a lightweight head and jointly optimized with the
hyperspherical classifier. We set $\lambda_{\mathrm{geo}}=0.2$.

For re-implemented comparison methods, common experimental settings, including the batch size, number of training epochs, data preprocessing, backbone architecture, and evaluation protocol, are matched whenever applicable. Method-specific components and hyperparameters, such as loss
weights, learning-rate schedules, classifiers, and additional training modules, follow the recommended settings in the original papers or official implementations without introducing additional validation data. For SAFE and PLOD, whose original formulations operate on feature
representations rather than a unified deep backbone, we construct ResNet18-based adaptations for the synthesized benchmarks while preserving their core learning mechanisms. Specifically, SAFE performs semantic feature enhancement on the learned ResNet18 representations, whereas PLOD performs candidate-constrained clustering in the learned feature space and uses the
resulting assignments to supervise the ResNet18 classifier. For the synthesized datasets, all experiments are repeated three times with different random seeds, and we report the mean classification accuracy and standard deviation. For the real-world datasets, the reported statistics are computed over the five folds.
\begin{table*}[t]

\centering
\caption{Accuracy comparisons on real-world partially labeled datasets. The best and second-best results are highlighted in bold and underlined, respectively.}
\label{tab:realworld}

\setlength{\tabcolsep}{6pt}
\renewcommand{\arraystretch}{1.2}

\setlength{\aboverulesep}{0pt}
\setlength{\belowrulesep}{0pt}
\setlength{\cmidrulesep}{0pt}

\resizebox{\textwidth}{!}{
\begin{tabular}{c|cccccccc}

\specialrule{0.9pt}{0pt}{0pt}
\noalign{\vskip 0.7pt}
\cmidrule[0.35pt]{1-9}
\noalign{\vskip 1.0pt}

\multirow{2}{*}{\textbf{Dataset}}
& \multicolumn{8}{c}{\textbf{Method}} \\
\cmidrule(l){2-9}

& \textbf{HP-PLL}
& PRODEN
& PiCO
& LS-PLL
& WSC
& SAFE
& PLOD
& ED-PLL \\

\midrule

\textbf{Lost}
& \textbf{79.75 $\pm$ 0.33\%}
& 65.17 $\pm$ 0.72\%
& 65.33 $\pm$ 0.75\%
& 66.67 $\pm$ 0.13\%
& 75.36 $\pm$ 0.44\%
& 72.67 $\pm$ 0.35\%
& \underline{77.33 $\pm$ 0.15\%}
& 76.78 $\pm$ 0.57\% \\

\textbf{MSRCv2}
& \textbf{61.36 $\pm$ 0.37\%}
& 52.00 $\pm$ 0.46\%
& 49.14 $\pm$ 0.57\%
& 51.42 $\pm$ 0.38\%
& 57.33 $\pm$ 0.67\%
& 47.60 $\pm$ 0.49\%
& 58.52 $\pm$ 0.18\%
& \underline{59.85 $\pm$ 0.33\%} \\

\textbf{BirdSong}
& \textbf{76.70 $\pm$ 0.12\%}
& 63.38 $\pm$ 0.52\%
& 61.29 $\pm$ 0.21\%
& 56.80 $\pm$ 0.63\%
& \underline{75.26 $\pm$ 0.43\%}
& 72.10 $\pm$ 0.37\%
& 72.00 $\pm$ 0.32\%
& 74.94 $\pm$ 0.17\% \\

\textbf{Soccer Player}
& 56.51 $\pm$ 0.25\%
& 51.45 $\pm$ 0.19\%
& 55.13 $\pm$ 0.48\%
& 54.65 $\pm$ 0.48\%
& 55.93 $\pm$ 0.57\%
& 53.79 $\pm$ 0.48\%
& \underline{57.37 $\pm$ 0.42\%}
& \textbf{58.23 $\pm$ 0.46\%} \\

\textbf{Yahoo! News}
& 65.55 $\pm$ 0.33\%
& 59.06 $\pm$ 0.38\%
& \underline{68.71 $\pm$ 0.22\%}
& 62.65 $\pm$ 0.35\%
& 65.88 $\pm$ 0.24\%
& 61.11 $\pm$ 0.31\%
& \textbf{69.90 $\pm$ 0.30\%}
& 62.34 $\pm$ 0.45\% \\

\noalign{\vskip 1.0pt}
\cmidrule[0.35pt]{1-9}
\noalign{\vskip 0.7pt}
\specialrule{0.9pt}{0pt}{0pt}

\end{tabular}
}

\end{table*}

\begin{table*}[t]

\centering
\caption{Classification accuracy (mean $\pm$ standard deviation) on synthesized benchmark datasets. F-MNIST and K-MNIST denote Fashion-MNIST and Kuzushiji-MNIST, respectively. The best and second-best results are highlighted in bold and underlined, respectively.}
\label{tab:disambiguation_acc}

\setlength{\tabcolsep}{5pt}
\renewcommand{\arraystretch}{1.2}

\setlength{\aboverulesep}{0pt}
\setlength{\belowrulesep}{0pt}
\setlength{\cmidrulesep}{0pt}

\resizebox{\textwidth}{!}{
\begin{tabular}{l c|cccccccc}

\specialrule{0.9pt}{0pt}{0pt}
\noalign{\vskip 0.7pt}
\cmidrule[0.35pt]{1-10}
\noalign{\vskip 1.0pt}

\multirow{2}{*}{\textbf{Dataset}}
& \multirow{2}{*}{\textbf{$q$}}
& \multicolumn{8}{c}{\textbf{Method}} \\
\cmidrule(l){3-10}
& & \textbf{HP-PLL} & PRODEN & PiCO & LS-PLL
& WSC & SAFE & PLOD & ED-PLL \\

\midrule

\multirow{3}{*}{\textbf{MNIST}}
& 0.1
& \textbf{99.72 $\pm$ 0.01\%}
& 98.89 $\pm$ 0.04\%
& 98.97 $\pm$ 0.12\%
& 98.83 $\pm$ 0.24\%
& 99.52 $\pm$ 0.13\%
& 99.57 $\pm$ 0.24\%
& \underline{99.68 $\pm$ 0.08\%}
& 99.27 $\pm$ 0.12\% \\

& 0.3
& \textbf{99.71 $\pm$ 0.02\%}
& 98.70 $\pm$ 0.02\%
& 98.85 $\pm$ 0.14\%
& 98.52 $\pm$ 0.36\%
& 99.51 $\pm$ 0.11\%
& 99.46 $\pm$ 0.25\%
& \underline{99.61 $\pm$ 0.14\%}
& 99.16 $\pm$ 0.09\% \\

& 0.5
& \textbf{99.68 $\pm$ 0.04\%}
& 98.65 $\pm$ 0.03\%
& 98.63 $\pm$ 0.03\%
& 98.39 $\pm$ 0.51\%
& 99.44 $\pm$ 0.08\%
& 99.46 $\pm$ 0.17\%
& \underline{99.49 $\pm$ 0.17\%}
& 98.75 $\pm$ 0.15\% \\

\midrule

\multirow{3}{*}{\textbf{F-MNIST}}
& 0.1
& \textbf{95.27 $\pm$ 0.04\%}
& 92.73 $\pm$ 0.03\%
& 93.36 $\pm$ 0.09\%
& 90.49 $\pm$ 0.29\%
& 94.57 $\pm$ 0.21\%
& 94.07 $\pm$ 0.21\%
& \underline{94.98 $\pm$ 0.17\%}
& 92.28 $\pm$ 0.17\% \\

& 0.3
& \textbf{94.98 $\pm$ 0.13\%}
& 92.54 $\pm$ 0.03\%
& 93.12 $\pm$ 0.12\%
& 89.78 $\pm$ 0.25\%
& \underline{94.31 $\pm$ 0.21\%}
& 93.66 $\pm$ 0.16\%
& \underline{94.31 $\pm$ 0.15\%}
& 90.88 $\pm$ 0.22\% \\

& 0.5
& \textbf{94.46 $\pm$ 0.16\%}
& 92.21 $\pm$ 0.04\%
& 92.88 $\pm$ 0.03\%
& 84.09 $\pm$ 0.56\%
& \underline{93.94 $\pm$ 0.22\%}
& 92.64 $\pm$ 0.22\%
& 93.74 $\pm$ 0.22\%
& 89.42 $\pm$ 0.49\% \\

\midrule

\multirow{3}{*}{\textbf{K-MNIST}}
& 0.1
& \textbf{99.07 $\pm$ 0.01\%}
& 96.76 $\pm$ 0.03\%
& 97.68 $\pm$ 0.06\%
& 92.52 $\pm$ 0.37\%
& \underline{98.77 $\pm$ 0.08\%}
& 98.51 $\pm$ 0.26\%
& 98.51 $\pm$ 0.08\%
& 96.82 $\pm$ 0.31\% \\

& 0.3
& \textbf{99.02 $\pm$ 0.12\%}
& 96.68 $\pm$ 0.04\%
& 97.34 $\pm$ 0.03\%
& 86.38 $\pm$ 0.34\%
& \underline{98.74 $\pm$ 0.13\%}
& 97.68 $\pm$ 0.27\%
& 97.84 $\pm$ 0.23\%
& 94.89 $\pm$ 0.18\% \\

& 0.5
& \textbf{98.70 $\pm$ 0.21\%}
& 96.31 $\pm$ 0.06\%
& 97.15 $\pm$ 0.12\%
& 78.85 $\pm$ 0.54\%
& \underline{98.68 $\pm$ 0.16\%}
& 96.80 $\pm$ 0.28\%
& 96.80 $\pm$ 0.18\%
& 91.52 $\pm$ 0.24\% \\

\midrule

\multirow{3}{*}{\textbf{CIFAR-10}}
& 0.1
& \textbf{95.11 $\pm$ 0.02\%}
& 94.11 $\pm$ 0.32\%
& 94.39 $\pm$ 0.18\%
& 84.31 $\pm$ 0.45\%
& 93.23 $\pm$ 0.04\%
& 91.24 $\pm$ 0.34\%
& \underline{94.86 $\pm$ 0.09\%}
& 89.57 $\pm$ 0.11\% \\

& 0.3
& \textbf{94.59 $\pm$ 0.08\%}
& 93.84 $\pm$ 0.39\%
& \underline{94.18 $\pm$ 0.12\%}
& 79.05 $\pm$ 0.52\%
& 93.19 $\pm$ 0.11\%
& 87.94 $\pm$ 0.22\%
& 93.17 $\pm$ 0.18\%
& 87.95 $\pm$ 0.32\% \\

& 0.5
& 93.37 $\pm$ 0.27\%
& \underline{93.43 $\pm$ 0.29\%}
& \textbf{93.58 $\pm$ 0.06\%}
& 67.82 $\pm$ 0.36\%
& 92.83 $\pm$ 0.21\%
& 84.16 $\pm$ 0.24\%
& 90.85 $\pm$ 0.15\%
& 85.72 $\pm$ 0.19\% \\

\midrule

\multirow{3}{*}{\textbf{CIFAR-100}}
& 0.01
& \textbf{76.89 $\pm$ 0.11\%}
& 71.31 $\pm$ 0.45\%
& 73.09 $\pm$ 0.39\%
& 53.45 $\pm$ 0.34\%
& 71.01 $\pm$ 0.33\%
& 67.87 $\pm$ 0.29\%
& \underline{75.95 $\pm$ 0.18\%}
& 62.11 $\pm$ 0.33\% \\

& 0.05
& \textbf{76.20 $\pm$ 0.33\%}
& 70.02 $\pm$ 0.39\%
& 72.74 $\pm$ 0.30\%
& 46.23 $\pm$ 0.45\%
& 70.61 $\pm$ 0.32\%
& 59.03 $\pm$ 0.25\%
& \underline{75.66 $\pm$ 0.21\%}
& 61.01 $\pm$ 0.21\% \\

& 0.10
& \textbf{72.82 $\pm$ 0.37\%}
& 68.87 $\pm$ 0.44\%
& 69.91 $\pm$ 0.24\%
& 32.78 $\pm$ 0.72\%
& 68.98 $\pm$ 0.22\%
& 56.35 $\pm$ 0.38\%
& \underline{71.97 $\pm$ 0.17\%}
& 59.86 $\pm$ 0.14\% \\

\noalign{\vskip 1.0pt}
\cmidrule[0.35pt]{1-10}
\noalign{\vskip 0.7pt}
\specialrule{0.9pt}{0pt}{0pt}

\end{tabular}
}

\end{table*}

\subsection{Compared Methods}

\subsubsection{Baseline Methods}

To demonstrate the effectiveness of the proposed HP-PLL method, we compare it with representative PLL methods covering progressive label-distribution refinement, contrastive prototype learning, label-smoothing-based regularization, weakly supervised contrastive learning, semantic feature enhancement, clustering-based disambiguation, and evidential uncertainty modeling. The compared methods include PRODEN~\cite{lv2020progressive},
PiCO~\cite{wang2021pico}, LS-PLL~\cite{3692070.3692704}, WSC~\cite{pmlr-v267-zhou25ab},
SAFE~\cite{Mei_Zhang_Fan_Jia_Chen_Li_2026}, PLOD~\cite{liu2026partial}, and ED-PLL~\cite{fan2026evidential}.

\begin{itemize}
    \item \textbf{PRODEN}~\cite{lv2020progressive}: A progressive
    identification method that iteratively updates model predictions and
    refines soft label distributions within candidate sets.

    \item \textbf{PiCO}~\cite{wang2021pico}: A contrastive
    prototype-based PLL framework that combines prototype learning with
    contrastive representation learning for candidate-label
    disambiguation.

    \item \textbf{LS-PLL}~\cite{3692070.3692704}: A
    label-smoothing-based deep PLL method that studies how softened
    supervision affects learning under ambiguous candidate labels.

    \item \textbf{WSC}~\cite{pmlr-v267-zhou25ab}: A weakly supervised
    contrastive learning method that progressively refines inter-instance
    semantic relations and uses them to construct contrastive supervision.

    \item \textbf{SAFE}~\cite{Mei_Zhang_Fan_Jia_Chen_Li_2026}: A
    semantic feature enhancement method that enhances observed representations with complementary semantic information by exploiting structures in both the feature and label spaces.

    \item \textbf{PLOD}~\cite{liu2026partial}: A semi-supervised
    clustering-based PLL method that performs candidate-label
    disambiguation through constrained $k$-means and subsequent model
    induction.

    \item \textbf{ED-PLL}~\cite{fan2026evidential}: An evidential deep
    PLL method that explicitly quantifies disambiguation uncertainty and
    avoids overly confident decisions when the available evidence is
    insufficient.
\end{itemize}

On both the real-world feature-based datasets and the synthesized image datasets, HP-PLL is compared with PRODEN, PiCO, LS-PLL, WSC, SAFE, PLOD, and ED-PLL. For the synthesized image datasets, all methods are evaluated under the unified ResNet18 setting. Method-specific hyperparameters follow the recommended settings in the original papers or official implementations, while all re-implemented methods are evaluated under the unified settings
described above.

\subsubsection{Results on Real-World PLL Datasets}

The comparison results on real-world PLL datasets are reported in
Table~\ref{tab:realworld}. HP-PLL achieves the best performance on three
of the five datasets, namely Lost, MSRCv2, and BirdSong.

Specifically, HP-PLL achieves 79.75\% on Lost, outperforming the
second-best method PLOD by 2.42 percentage points. On MSRCv2, HP-PLL
reaches 61.36\%, exceeding ED-PLL by 1.51 percentage points. On BirdSong,
HP-PLL obtains the highest accuracy of 76.70\%, outperforming the
second-best WSC by 1.44 percentage points. These results support the
effectiveness of hyperspherical prototype geometry for disambiguation
under naturally occurring ambiguous supervision.

On Soccer Player, ED-PLL achieves the highest accuracy of 58.23\%,
followed by PLOD with 57.37\%, while HP-PLL obtains 56.51\%. On Yahoo!
News, PLOD achieves the best result of 69.90\%, followed by PiCO with
68.71\%, while HP-PLL obtains 65.55\%. Overall, HP-PLL achieves the best
results on three of the five real-world benchmarks, demonstrating
competitive performance across datasets with diverse ambiguity patterns.

\subsubsection{Results on Synthesized PLL Datasets}

{
As shown in Table~\ref{tab:disambiguation_acc}, HP-PLL achieves the highest mean accuracy in 14 of the 15 ambiguity settings. The only exception is CIFAR-10 with $q=0.5$, where PiCO achieves 93.58\%, followed by PRODEN with 93.43\%, while HP-PLL obtains 93.37\%, only 0.21 percentage points below PiCO. Across MNIST, Fashion-MNIST, Kuzushiji-MNIST, and CIFAR-100, HP-PLL ranks first at every evaluated ambiguity level. These results demonstrate the robustness of geometry-induced concentration across different visual complexities, label-space sizes, and ambiguity levels.
}

\begin{figure*}[t]
    \centering
    \begin{tikzpicture}
        \node[inner sep=0] (img) {\includegraphics[width=\linewidth]{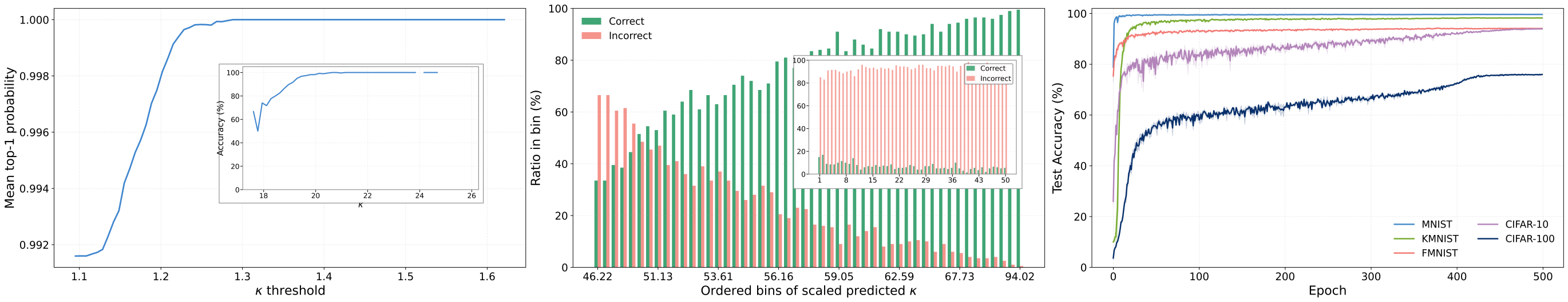}};
        \begin{scope}[
            shift={(img.south west)},
            x={(img.south east)},
            y={(img.north west)}
        ]
            \node at (0.20,-0.06)
{\fontsize{7.5pt}{9pt}\selectfont (a) $\kappa$-thresholded accuracy};

\node at (0.50,-0.06)
{\fontsize{7.5pt}{9pt}\selectfont (b) Prediction outcomes vs.\ concentration $\kappa$};

\node at (0.85,-0.06)
{\fontsize{7.5pt}{9pt}\selectfont (c) Training accuracy curves on datasets};
        \end{scope}
    \end{tikzpicture}
    \caption{Analysis of learned concentration and training dynamics.}
    \vspace{-0.4cm}
    \label{fig:example}
\end{figure*}

\subsection{Ablation Study}

\subsubsection{Ablation Settings}
To investigate the contribution of each component in HP-PLL, we conduct ablation experiments on CIFAR-10 with $q=0.3$ and CIFAR-100 with $q=0.05$. We construct several variants by removing key modules of the proposed framework. For compactness, we denote geometry-aware prototype adaptation as PA in the ablation table. The variant \emph{w/o $\mathcal{L}_{\mathrm{geo}}$} removes the geometry-induced supervision loss $\mathcal{L}_{\mathrm{geo}}$. The variant \emph{w/o $\kappa_i$} removes the instance-wise concentration mechanism. The variant \emph{w/o PA} removes the geometry-aware prototype adaptation module. The variant \emph{w/o $\kappa_i$ \& PA} removes both the instance-wise concentration mechanism and the geometry-aware prototype adaptation module. The full model includes all components.

\subsubsection{Ablation Results and Analysis}

\begin{table}[t]
\centering
\caption{Ablation study on CIFAR-10 ($q=0.3$) and CIFAR-100 ($q=0.05$).}
\label{tab:ablation}

\setlength{\tabcolsep}{5pt}
\renewcommand{\arraystretch}{1.15}

\setlength{\aboverulesep}{0pt}
\setlength{\belowrulesep}{0pt}
\setlength{\cmidrulesep}{0pt}

\begin{tabular}{lcc}

\specialrule{0.9pt}{0pt}{0pt}
\noalign{\vskip 0.7pt}
\cmidrule[0.35pt]{1-3}
\noalign{\vskip 1.0pt}

\textbf{Variant}
& \textbf{CIFAR-10}
& \textbf{CIFAR-100} \\

\midrule

w/o $\mathcal{L}_{\mathrm{geo}}$
& 94.30 $\pm$ 0.09\%
& 75.94 $\pm$ 0.18\% \\

w/o $\kappa_i$
& 94.05 $\pm$ 0.15\%
& 75.20 $\pm$ 0.24\% \\

w/o PA
& 94.10 $\pm$ 0.11\%
& 75.13 $\pm$ 0.31\% \\

w/o $\kappa_i$ \& PA
& 93.89 $\pm$ 0.07\%
& 75.11 $\pm$ 0.29\% \\

\textbf{HP-PLL}
& \textbf{94.59 $\pm$ 0.08\%}
& \textbf{76.20 $\pm$ 0.33\%} \\

\noalign{\vskip 1.0pt}
\cmidrule[0.35pt]{1-3}
\noalign{\vskip 0.7pt}
\specialrule{0.9pt}{0pt}{0pt}

\end{tabular}
\end{table}

The ablation results are reported in Table~\ref{tab:ablation}. The full HP-PLL achieves the best performance on both datasets, reaching
94.59\% on CIFAR-10 and 76.20\% on CIFAR-100. Removing $\mathcal{L}_{\mathrm{geo}}$ reduces the accuracy by 0.29 and 0.26
percentage points, respectively, confirming the benefit of geometry-induced concentration supervision. Removing $\kappa_i$ leads to larger drops of 0.54 and 1.00 percentage points, demonstrating the importance of
instance-wise posterior sharpness control. Removing PA reduces the results to 94.10\% and 75.13\%, while removing both $\kappa_i$ and PA yields the lowest results of 93.89\% and 75.11\%. These results confirm that geometry-induced supervision, instance-wise concentration control, and geometry-aware prototype adaptation provide complementary benefits.

\begin{figure}[t]
    \centering
    \includegraphics[width=\linewidth]{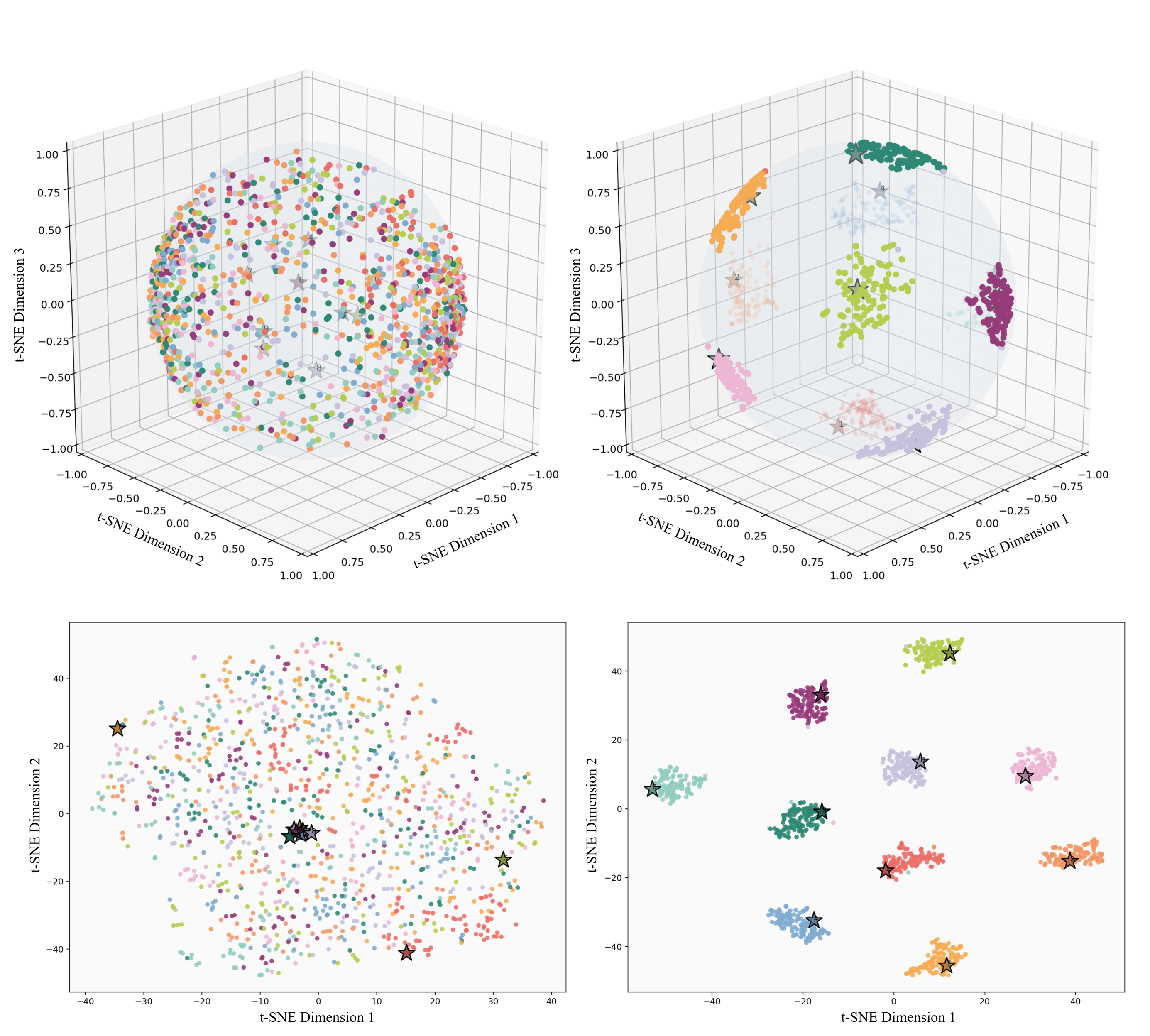}
    \caption{Visualization of learned representations in three dimensions (top) and two dimensions (bottom). The axes denote the corresponding embedding dimensions.}
    \vspace{-0.3cm}
    \label{fig:t-SNE}
\end{figure}

\subsection{Sensitivity Analysis of Warm-up Epoch}

We further investigate the sensitivity of HP-PLL to the warm-up epoch $T_w$, which determines when geometry-induced concentration supervision and geometry-aware prototype weighting are activated. We evaluate $T_w\in\{0,5,10,15,20\}$ on CIFAR-10 with $q=0.1$ and CIFAR-100 with $q=0.01$, while keeping all other experimental settings unchanged. The results are reported in Table~\ref{tab:warmup}. Performance improves as $T_w$ increases from 0 to 10, suggesting that an appropriate warm-up stage allows the class prototypes to reach a more stable configuration before they are used for geometry-based coherence estimation. The results remain nearly unchanged at $T_w=15$, whereas a further increase to $T_w=20$ provides no additional improvement. These observations indicate that HP-PLL is relatively insensitive to moderate variations around the selected setting and that a short warm-up period is sufficient for subsequent geometry-aware learning.

\subsection{Computational Complexity Analysis}

\begin{table}[t]
\centering
\caption{Sensitivity analysis of the warm-up epoch $T_w$ on CIFAR-10 ($q = 0.1$) and CIFAR-100 ($q = 0.01$) datasets.}
\label{tab:warmup}

\setlength{\tabcolsep}{5pt}
\renewcommand{\arraystretch}{1.15}

\setlength{\aboverulesep}{0pt}
\setlength{\belowrulesep}{0pt}
\setlength{\cmidrulesep}{0pt}

\begin{tabular}{lcc}

\specialrule{0.9pt}{0pt}{0pt}
\noalign{\vskip 0.7pt}
\cmidrule[0.35pt]{1-3}
\noalign{\vskip 1.0pt}

\textbf{$T_w$} 
& \textbf{CIFAR-10} 
& \textbf{CIFAR-100} \\

\midrule

0  
& 94.02 $\pm$ 0.03\% 
& 74.92 $\pm$ 0.14\% \\

5  
& 94.53 $\pm$ 0.02\% 
& 75.77 $\pm$ 0.09\% \\

10 
& \textbf{95.11 $\pm$ 0.02\%} 
& \textbf{76.89 $\pm$ 0.11\%} \\

15 
& \underline{95.01 $\pm$ 0.05\%} 
& \underline{76.87 $\pm$ 0.10\%} \\

20 
& 94.89 $\pm$ 0.03\% 
& 76.34 $\pm$ 0.13\% \\

\noalign{\vskip 1.0pt}
\cmidrule[0.35pt]{1-3}
\noalign{\vskip 0.7pt}
\specialrule{0.9pt}{0pt}{0pt}

\end{tabular}

\vspace{-0.3cm}
\end{table}

\begin{table}[t]
\centering
\caption{Computational cost comparison under the unified ResNet18 setting.
Params and FLOPs are reported in M and G, respectively, and runtime in
ms/iter.}
\label{tab:complexity}

\setlength{\tabcolsep}{5pt}
\renewcommand{\arraystretch}{1.15}

\setlength{\aboverulesep}{0pt}
\setlength{\belowrulesep}{0pt}
\setlength{\cmidrulesep}{0pt}

\begin{tabular}{lcccc}

\specialrule{0.9pt}{0pt}{0pt}
\noalign{\vskip 0.7pt}
\cmidrule[0.35pt]{1-5}
\noalign{\vskip 1.0pt}

\textbf{Method}
& \textbf{Params}
& \textbf{FLOPs}
& \textbf{Train}
& \textbf{Infer} \\

\midrule

\textbf{HP-PLL} 
& 11.174M 
& 284.408G 
& 76.610 
& 26.797 \\

PRODEN     
& 11.174M 
& 284.376G 
& 66.544 
& 26.065 \\

PiCO   
& 11.174M 
& 284.544G 
& 135.543 
& 26.827 \\

LS-PLL   
& 11.174M 
& 293.788G 
& 139.519 
& 28.432 \\

WSC   
& 11.965M 
& 284.376G 
& 206.550 
& 24.791 \\

SAFE   
& 11.705M 
& 284.647G 
& 142.376 
& 26.881 \\

PLOD
& 11.174M
& 284.376G
& 97.419 
& 26.775 \\

ED-PLL 
& 11.174M 
& 284.376G 
& 75.626  
& 18.237 \\

\noalign{\vskip 1.0pt}
\cmidrule[0.35pt]{1-5}
\noalign{\vskip 0.7pt}
\specialrule{0.9pt}{0pt}{0pt}

\end{tabular}

\vspace{-0.3cm}
\end{table}

Table~\ref{tab:complexity} compares the number of parameters, floating-point operations (FLOPs), training iteration time, and inference iteration time under the same ResNet18 backbone, hardware platform, and batch size of 256, while accounting for method-specific additional components. FLOPs are measured for one batch, and both training and inference times are reported as milliseconds per batch iteration. As shown in Table~\ref{tab:complexity}, HP-PLL contains 11.174M parameters and requires 284.408G FLOPs. Its training iteration time is 76.610 ms, close to the 75.626 ms required by ED-PLL and lower than those of PiCO, LS-PLL, WSC, SAFE, and PLOD. During inference, HP-PLL requires 26.797 ms per iteration and remains computationally comparable to the other ResNet18-based methods. This is because geometry-induced concentration supervision and geometry-aware prototype adaptation are applied only during training and introduce no additional computation at inference. Overall, HP-PLL achieves a favorable balance between computational efficiency and classification performance.

\subsection{Analysis of Geometry-Induced Concentration}

We further investigate whether the learned concentration parameter $\kappa$ reflects the reliability and ambiguity of individual instances. As shown in Fig.~\ref{fig:example}(a), we progressively retain instances whose concentration values exceed a given threshold and evaluate their classification accuracy. The accuracy increases consistently with the threshold, indicating a positive association between learned concentration and prediction reliability. A consistent trend is observed in Fig.~\ref{fig:example}(b). As $\kappa$
increases, the proportion of correctly classified instances generally increases, whereas the proportion of incorrectly classified instances decreases. These observations show that the learned concentration is systematically related to prediction outcomes rather than acting as an unconstrained logit-scaling factor. This behavior is consistent with the proposed geometry-to-concentration mechanism. During training, $\kappa_i$ is explicitly supervised by the geometry-induced target $\kappa_{i,\mathrm{geo}}$, which increases monotonically with calibrated candidate coherence. Consequently, instances with more coherent candidate prototype directions tend to receive larger concentration values, whereas geometrically conflicted candidate sets tend to produce smaller values. The empirical association between $\kappa$, candidate coherence, and prediction correctness therefore supports the intended role of geometry-induced concentration supervision in adapting posterior sharpness to instance-specific ambiguity.

\begin{figure*}[t]
    \centering
    \begin{tikzpicture}
        \node[inner sep=0] (img) {\includegraphics[width=\linewidth]{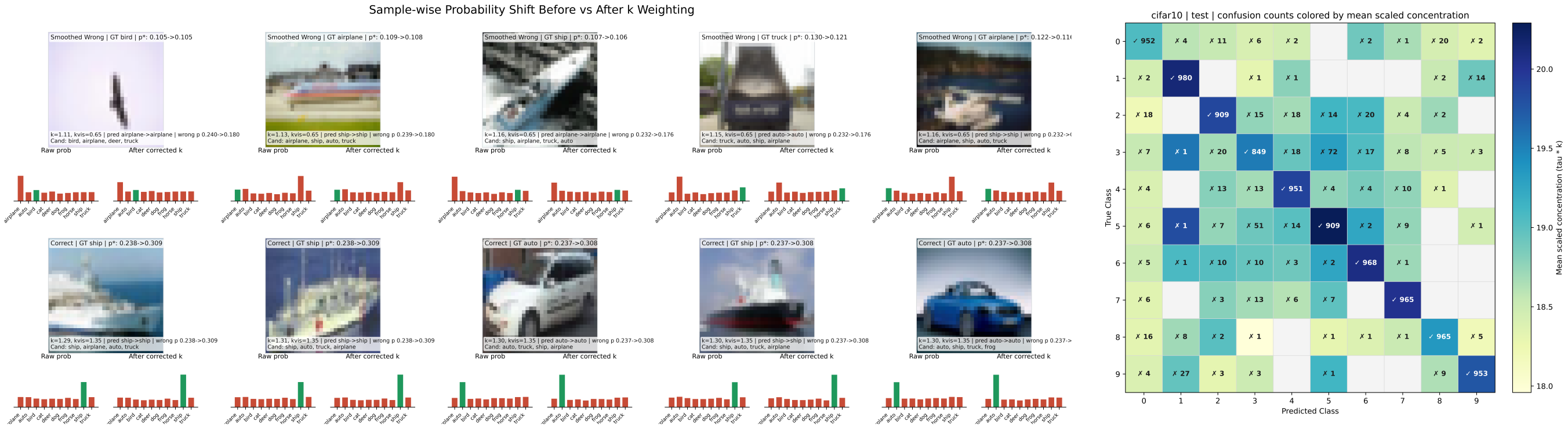}};
        \begin{scope}[shift={(img.south west)}, x={(img.south east)}, y={(img.north west)}]
            \node at (0.370,-0.05) {\fontsize{7.5pt}{9pt}\selectfont (a) Visualization of disambiguation};
            \node at (0.840,-0.05) {\fontsize{7.5pt}{9pt}\selectfont (b) Confusion matrix};
        \end{scope}
    \end{tikzpicture}
    \caption{Visualization of disambiguation results and confusion matrix.}
    \vspace{-0.3cm}
    \label{fig:datu}
\end{figure*}

\subsection{Training Dynamics and Stability Analysis}

We further examine the training dynamics of HP-PLL on MNIST, Fashion-MNIST, Kuzushiji-MNIST, CIFAR-10, and CIFAR-100. The ambiguity level is set to $q=0.3$ for MNIST, Fashion-MNIST, Kuzushiji-MNIST, and CIFAR-10, and to $q=0.05$ for CIFAR-100 because of its larger label space. As shown in Fig.~\ref{fig:example}(c), the training accuracy increases steadily and approaches convergence on all five datasets without evident late-stage degradation. This behavior indicates stable optimization across datasets with different visual characteristics and ambiguity settings. The observed stability is consistent with the design of HP-PLL. Instance-wise concentration moderates posterior sharpness for ambiguous instances, while geometry-aware prototype adaptation reduces the influence of unreliable candidate signals during prototype refinement.
\subsection{Visualization of Disambiguation Behavior}

To further examine the disambiguation behavior of HP-PLL, we provide qualitative analyses of prediction dynamics, learned representations, and final classification patterns. Fig.~\ref{fig:datu}(a) illustrates the effect of concentration modulation on the predicted posterior. Incorrectly classified instances tend to exhibit smaller concentration values and smoother posterior distributions, whereas correctly classified instances are generally associated with larger concentration values and sharper posteriors. This pattern is consistent with the intended role of instance-wise concentration in adapting posterior sharpness according to instance reliability. We further visualize the learned representations using t-distributed
stochastic neighbor embedding (t-SNE) in Fig.~\ref{fig:t-SNE}. Although the original representations lie on the hypersphere, t-SNE provides a low-dimensional visualization of their relative organization. The resulting projection suggests improved intra-class compactness and inter-class separation after training. The axes correspond to dimensions of the t-SNE embedding space rather than the original physical or semantic feature dimensions. Finally, Fig.~\ref{fig:datu}(b) presents the confusion matrix of the final predictions. The dominant diagonal structure indicates that most instances are correctly classified, while the off-diagonal responses remain relatively limited. The associated concentration patterns further show that larger concentration values tend to occur more frequently for correct predictions, which is consistent with the quantitative concentration analysis above.

\section{Theoretical Analysis}

\subsection{Geometric Preliminaries}
\label{sec:geometric_preliminaries}

In our hyperspherical prototype-based PLL framework, the candidate set of an instance induces a set of candidate directions on the unit hypersphere. We characterize their coherence through a candidate prototype mixture.

For instance $\mathbf{x}_i$, let
$\hat{\mathbf{p}}_i\in\Delta(S_i)$ denote its current candidate-masked
posterior. We define
\begin{equation}
\mathbf{u}_i=\sum_{c\in S_i}\hat p_{ic}\mathbf{p}_c,
\label{eq:geom_mixture}
\end{equation}
and use its resultant length
\begin{equation}
\rho_i=\|\mathbf{u}_i\|_2
\label{eq:geom_rho}
\end{equation}
to measure candidate-set coherence.

Since the raw resultant length is affected by the candidate set size, we further introduce a size-aware calibration
\begin{equation}
\bar\rho_i
=
\operatorname{clip}
\left(
\frac{\rho_i-\rho_0(|S_i|)}
{1-\rho_0(|S_i|)},
0,1
\right),
\label{eq:geom_rho_calib}
\end{equation}
where $\rho_0(s)$ is a size-dependent baseline estimated after warm-up,
\begin{equation}
\rho_0(s)
=
\frac{1}{|\mathcal I_s|}
\sum_{i\in\mathcal I_s}
\left\|
\sum_{c\in S_i}\frac{1}{s}\mathbf{p}_c^{\,\mathrm{warm}}
\right\|_2,
\qquad
\mathcal I_s=\{i \mid |S_i|=s\}.
\label{eq:geom_rho0}
\end{equation}
The calibrated score $\bar\rho_i$ is used in the following sections as a geometry-based coherence signal.

\subsection{Theoretical Motivation}
\label{sec:theory}
We next provide several propositions that characterize the key geometric properties underlying HP-PLL. Specifically, the analysis establishes the relationship between candidate-prototype dispersion and resultant length, the role of concentration in controlling posterior sharpness, and the effect of coherence-aware weighting on prototype adaptation.

\paragraph{Candidate Geometry and Coherence}
For a partially labeled instance, let
\[
\mathbf{u}=\sum_{c\in S}\alpha_c \mathbf{p}_c,
\qquad
\alpha\in\Delta(S),
\qquad
\|\mathbf{p}_c\|_2=1,
\]
be the candidate prototype mixture, where $S$ is the candidate label set, $\alpha$ is the current candidate belief, and $\mathbf{p}_c$ is the normalized prototype of class $c$. 
Its resultant length
\[
\rho=\|\mathbf{u}\|_2
\]
is used in our method to characterize candidate set coherence.

\begin{proposition}
\label{prop:rho_dispersion}
The squared resultant length of the candidate prototype mixture satisfies
\begin{equation}
\|\mathbf{u}\|_2^2
=
1-\frac{1}{2}\sum_{c,j\in S}\alpha_c\alpha_j\|\mathbf{p}_c-\mathbf{p}_j\|_2^2.
\label{eq:rho_dispersion}
\end{equation}
Hence, the squared resultant length is exactly the complement of the weighted pairwise dispersion among candidate prototypes.
\end{proposition}

\noindent\textit{Proof.}
Since $\sum_{c\in S}\alpha_c=1$ and $\|\mathbf{p}_c\|_2=1$, we have
\[
\left\|\sum_{c\in S}\alpha_c \mathbf{p}_c\right\|_2^2
=
\sum_{c,j\in S}\alpha_c\alpha_j \mathbf{p}_c^\top \mathbf{p}_j.
\]
Using
\[
\|\mathbf{p}_c-\mathbf{p}_j\|_2^2
=
\|\mathbf{p}_c\|_2^2+\|\mathbf{p}_j\|_2^2-2\mathbf{p}_c^\top \mathbf{p}_j
=
2-2\mathbf{p}_c^\top \mathbf{p}_j,
\]
we obtain
\[
\mathbf{p}_c^\top \mathbf{p}_j
=
1-\frac{1}{2}\|\mathbf{p}_c-\mathbf{p}_j\|_2^2.
\]
Substituting this into the expansion above gives Eq.~\eqref{eq:rho_dispersion}. \hfill $\square$

\vspace{0.5em}
Proposition~\ref{prop:rho_dispersion} provides a direct geometric interpretation of the resultant length $\rho$. A larger $\rho$ corresponds to smaller weighted pairwise dispersion among candidate prototypes and therefore stronger directional coherence. This relationship provides the geometric basis for using $\rho$, and subsequently its calibrated form $\bar\rho$, as a surrogate for candidate-set coherence.

\paragraph{Coherence and Posterior Sharpness}
Let
\[
u_c = \mathbf{z}^\top \mathbf{p}_c,
\qquad
\pi_c(\kappa)=\frac{\exp(\kappa u_c)}{\sum_{j=1}^{C}\exp(\kappa u_j)}
\]
be the class posterior induced by concentration $\kappa>0$ for a fixed feature $\mathbf{z}$ and prototypes $\{\mathbf{p}_c\}_{c=1}^{C}$. 
This posterior has the same functional form as the classifier used in our method.

\begin{proposition}
\label{prop:k_sharpness}
For fixed feature--prototype similarities $\{u_c\}_{c=1}^{C}$, the instance-wise concentration parameter $\kappa$ monotonically controls posterior sharpness. 
If $u_a=\max_j u_j$, then
\begin{equation}
\frac{d\pi_a(\kappa)}{d\kappa}
=
\pi_a(\kappa)\Bigl(u_a-\sum_{j=1}^{C}\pi_j(\kappa)u_j\Bigr)\ge 0,
\label{eq:top_prob_monotone}
\end{equation}
with strict inequality unless all $u_j$ are equal. Moreover, the posterior entropy
\[
H(\kappa)=-\sum_{c=1}^{C}\pi_c(\kappa)\log\pi_c(\kappa)
\]
satisfies
\begin{equation}
\frac{dH(\kappa)}{d\kappa}
=
-\kappa\,\mathrm{Var}_{\pi(\kappa)}(u)\le 0.
\label{eq:entropy_monotone}
\end{equation}
Therefore, increasing $\kappa$ makes the posterior sharper, while decreasing $\kappa$ makes it smoother.
\end{proposition}

\noindent\textit{Proof.}
The derivative of $\pi_a(\kappa)$ follows directly from the softmax form,
\[
\frac{d\pi_a(\kappa)}{d\kappa}
=
\pi_a(\kappa)\left(u_a-\sum_{j=1}^{C}\pi_j(\kappa)u_j\right).
\]
Since $u_a$ is the largest similarity, we have
\(
u_a\ge \sum_j \pi_j(\kappa)u_j
\),
which proves Eq.~\eqref{eq:top_prob_monotone}. 
For the entropy, using
\[
\log \pi_c(\kappa)=\kappa u_c-\log\sum_j e^{\kappa u_j},
\]
one obtains the standard Gibbs identity
\[
\frac{dH(\kappa)}{d\kappa}
=
-\kappa\,\mathrm{Var}_{\pi(\kappa)}(u)\le 0.
\]
Thus, posterior entropy decreases monotonically as $\kappa$ increases. \hfill $\square$

\vspace{0.5em}
Proposition~\ref{prop:k_sharpness} explains why the instance-wise
concentration parameter should be explicitly modeled. It serves as the direct sharpness control variable of the classifier.
However, this proposition alone does not specify how $\kappa$ should be chosen for a partially labeled instance. 
To connect sharpness with candidate ambiguity, we introduce a geometry-induced target concentration.

\begin{corollary}
\label{cor:rho_to_k}
Let $g:[0,1]\rightarrow \mathbb{R}_{+}$ be a strictly increasing function and define the target concentration by
\[
\kappa_{\mathrm{geo}}=g(\bar\rho),
\]
where $\bar\rho$ is the calibrated candidate coherence. Then, under the posterior
\[
\pi_c(\kappa)=\frac{\exp(\kappa u_c)}{\sum_{j=1}^{C}\exp(\kappa u_j)},
\]
the top-class probability is monotonically increasing in $\bar\rho$, while the posterior entropy is monotonically decreasing in $\bar\rho$.
\end{corollary}

\noindent\textit{Proof.}
By Proposition~\ref{prop:k_sharpness}, the top-class probability is monotonically increasing in $\kappa$, and the posterior entropy is monotonically decreasing in $\kappa$. 
Since $\kappa_{\mathrm{geo}}=g(\bar\rho)$ is strictly increasing in $\bar\rho$, the same monotonicity holds with respect to $\bar\rho$. \hfill $\square$

\vspace{0.5em}
Corollary~\ref{cor:rho_to_k} provides the theoretical bridge between candidate geometry and concentration learning. Once coherence is mapped to a target concentration through a monotone transformation, more
coherent candidate sets imply sharper target posteriors, whereas more conflicted candidate sets imply smoother ones.
This justifies our use of a geometry-derived target concentration to explicitly supervise the learned instance-wise concentration parameter.

\paragraph{Coherence-Aware Prototype Adaptation}
Besides supervising concentration, HP-PLL also uses candidate coherence to control prototype update strength. 
This weighting is based on the assumption that high-coherence instances provide more reliable information for refining class directions, whereas low-coherence instances should contribute more conservatively.

Let $\gamma_i\in[0,1]$ denote the reliability of instance $i$ for prototype updating, and let
\[
r_i=a+(1-a)\bar\rho_i,
\qquad a\in(0,1),
\]
be the coherence-aware update factor used in our method.

\begin{proposition}
\label{prop:weighted_reliability}
If $\gamma_i$ is non-decreasing in $\bar\rho_i$, then coherence-aware weighting improves the average reliability of instances participating in prototype adaptation,
\begin{equation}
\frac{\mathbb{E}[r_i\gamma_i]}{\mathbb{E}[r_i]}
\ge
\mathbb{E}[\gamma_i].
\label{eq:weighted_reliability}
\end{equation}
\end{proposition}

\noindent\textit{Proof.}
Since both $r_i$ and $\gamma_i$ are non-decreasing functions of $\bar\rho_i$, their covariance is nonnegative,
\[
\mathrm{Cov}(r_i,\gamma_i)\ge 0.
\]
Hence,
\[
\mathbb{E}[r_i\gamma_i]
\ge
\mathbb{E}[r_i]\mathbb{E}[\gamma_i].
\]
Dividing both sides by $\mathbb{E}[r_i]>0$ yields Eq.~\eqref{eq:weighted_reliability}. \hfill $\square$

\vspace{0.5em}
Proposition~\ref{prop:weighted_reliability} clarifies the role of coherence-aware prototype adaptation. 
Under the natural assumption that geometrically coherent instances tend to be more reliable, weighting prototype updates by coherence increases the average reliability of instances that drive prototype refinement. 
This explains why geometry-consistent prototype adaptation is helpful for reducing prototype contamination under ambiguous supervision.

\vspace{0.5em}

Taken together, the above results support the overall design of HP-PLL from three complementary aspects. First, the resultant length provides a principled geometry-based measure of candidate-set coherence. Second, the concentration parameter serves as the direct control variable of posterior sharpness. Third, coherence-aware prototype weighting improves the reliability of the instances used for prototype adaptation. These observations jointly motivate our geometry-induced concentration learning framework for partial-label disambiguation.

\section{Conclusion}

In this paper, we have proposed HP-PLL, a hyperspherical prototype-based framework for PLL. By mapping both instance features and class prototypes onto the unit hypersphere, HP-PLL reformulates partial-label disambiguation from a geometric perspective. The proposed instance-wise concentration parameter $\kappa$ adaptively controls posterior sharpness, while a geometry-induced target concentration derived from candidate prototype coherence explicitly supervises its learning. In addition, the same geometry signal is used to regulate prototype adaptation, improving robustness under ambiguous supervision.

Extensive experiments on both real-world and synthesized PLL benchmarks demonstrate that HP-PLL achieves stable and competitive performance. Ablation studies verify the effectiveness of each component, while
concentration and visualization analyses show that the learned concentration parameter is consistently associated with instance reliability.

These results highlight the importance of considering not only which candidate label should be selected, but also how concentrated the posterior should be under different levels of candidate ambiguity. Overall, the findings demonstrate the utility of hyperspherical prototype geometry for coupling candidate-set coherence with instance-wise posterior concentration in PLL.

\section*{Acknowledgments}
This work was funded by the Natural Science Foundation of Shandong Province (Project No. ZR2024QF119 and No. 24-4-4-zrjj-89-jch), the China
Postdoctoral Science Foundation (Project No. 2025M771692), the National Natural Science Foundation of China (Project No. 62401309 and No. 62376130).


\bibliographystyle{IEEEtran}
\bibliography{references}

@article{cour2011learning,
  title={Learning from partial labels},
  author={Cour, Timothee and Sapp, Ben and Taskar, Ben},
  journal={The Journal of Machine Learning Research},
  volume={12},
  pages={1501--1536},
  year={2011},
  publisher={JMLR. org}
}

@inproceedings{zhang2015solving,
  title={Solving the partial label learning problem: An instance-based approach.},
  author={Zhang, Min-Ling and Yu, Fei},
  booktitle={IJCAI},
  pages={4048--4054},
  year={2015}
}

@article{feng2020provably,
  title={Provably consistent partial-label learning},
  author={Feng, Lei and Lv, Jiaqi and Han, Bo and Xu, Miao and Niu, Gang and Geng, Xin and An, Bo and Sugiyama, Masashi},
  journal={Advances in neural information processing systems},
  volume={33},
  pages={10948--10960},
  year={2020}
}

@inproceedings{lv2020progressive,
  title={Progressive identification of true labels for partial-label learning},
  author={Lv, Jiaqi and Xu, Miao and Feng, Lei and Niu, Gang and Geng, Xin and Sugiyama, Masashi},
  booktitle={international conference on machine learning},
  pages={6500--6510},
  year={2020},
  organization={PMLR}
}

@inproceedings{wang2021pico,
  title={Pico: Contrastive label disambiguation for partial label learning},
  author={Wang, Haobo and Xiao, Ruixuan and Li, Yixuan and Feng, Lei and Niu, Gang and Chen, Gang and Zhao, Junbo},
  booktitle={International conference on learning representations},
  year={2021}
}

@inproceedings{zhang2021exploiting,
  title={Exploiting class activation value for partial-label learning},
  author={Zhang, Fei and Feng, Lei and Han, Bo and Liu, Tongliang and Niu, Gang and Qin, Tao and Sugiyama, Masashi},
  booktitle={International conference on learning representations},
  year={2021}
}

@inproceedings{xu2023progressive,
  title={Progressive purification for instance-dependent partial label learning},
  author={Xu, Ning and Liu, Biao and Lv, Jiaqi and Qiao, Congyu and Geng, Xin},
  booktitle={International Conference on machine learning},
  pages={38551--38565},
  year={2023},
  organization={PMLR}
}

@book{mardia2009directional,
  title={Directional statistics},
  author={Mardia, Kanti V and Jupp, Peter E},
  year={2009},
  publisher={John Wiley \& Sons}
}

@article{liu2012conditional,
  title={A conditional multinomial mixture model for superset label learning},
  author={Liu, Liping and Dietterich, Thomas},
  journal={Advances in neural information processing systems},
  volume={25},
  year={2012}
}

@inproceedings{wen2021leveraged,
  title={Leveraged weighted loss for partial label learning},
  author={Wen, Hongwei and Cui, Jingyi and Hang, Hanyuan and Liu, Jiabin and Wang, Yisen and Lin, Zhouchen},
  booktitle={International conference on machine learning},
  pages={11091--11100},
  year={2021},
  organization={PMLR}
}

@inproceedings{wu2024distilling,
  title={Distilling reliable knowledge for instance-dependent partial label learning},
  author={Wu, Dong-Dong and Wang, Deng-Bao and Zhang, Min-Ling},
  booktitle={Proceedings of the AAAI Conference on Artificial Intelligence},
  volume={38},
  number={14},
  pages={15888--15896},
  year={2024}
}

@inproceedings{liu2017sphereface,
  title={Sphereface: Deep hypersphere embedding for face recognition},
  author={Liu, Weiyang and Wen, Yandong and Yu, Zhiding and Li, Ming and Raj, Bhiksha and Song, Le},
  booktitle={Proceedings of the IEEE conference on computer vision and pattern recognition},
  pages={212--220},
  year={2017}
}

@inproceedings{tian2024crosel,
  title={Crosel: Cross selection of confident pseudo labels for partial-label learning},
  author={Tian, Shiyu and Wei, Hongxin and Wang, Yiqun and Feng, Lei},
  booktitle={Proceedings of the IEEE/CVF conference on computer vision and pattern recognition},
  pages={19479--19488},
  year={2024}
}

@inproceedings{deng2019arcface,
  title={Arcface: Additive angular margin loss for deep face recognition},
  author={Deng, Jiankang and Guo, Jia and Xue, Niannan and Zafeiriou, Stefanos},
  booktitle={Proceedings of the IEEE/CVF conference on computer vision and pattern recognition},
  pages={4690--4699},
  year={2019}
}

@article{banerjee2005clustering,
  title={Clustering on the Unit Hypersphere using von Mises-Fisher Distributions.},
  author={Banerjee, Arindam and Dhillon, Inderjit S and Ghosh, Joydeep and Sra, Suvrit and Ridgeway, Greg},
  journal={Journal of Machine Learning Research},
  volume={6},
  number={9},
  year={2005}
}

@inproceedings{scott2021mises,
  title={von mises-fisher loss: An exploration of embedding geometries for supervised learning},
  author={Scott, Tyler R and Gallagher, Andrew C and Mozer, Michael C},
  booktitle={Proceedings of the IEEE/CVF international conference on computer vision},
  pages={10612--10622},
  year={2021}
}

@article{lv2024makes,
  title={What makes partial-label learning algorithms effective?},
  author={Lv, Jiaqi and Liu, Yangfan and Xia, Shiyu and Xu, Ning and Xu, Miao and Niu, Gang and Zhang, Min-Ling and Sugiyama, Masashi and Geng, Xin},
  journal={Advances in Neural Information Processing Systems},
  volume={37},
  pages={89513--89534},
  year={2024}
}

@article{lecun2002gradient,
  title={Gradient-based learning applied to document recognition},
  author={LeCun, Yann and Bottou, L{\'e}on and Bengio, Yoshua and Haffner, Patrick},
  journal={Proceedings of the IEEE},
  volume={86},
  number={11},
  pages={2278--2324},
  year={2002},
  publisher={Ieee}
}

@article{xiao2017fashion,
  title={Fashion-mnist: a novel image dataset for benchmarking machine learning algorithms},
  author={Xiao, Han and Rasul, Kashif and Vollgraf, Roland},
  journal={arXiv preprint arXiv:1708.07747},
  year={2017}
}

@article{clanuwat2018deep,
  title={Deep learning for classical japanese literature},
  author={Clanuwat, Tarin and Bober-Irizar, Mikel and Kitamoto, Asanobu and Lamb, Alex and Yamamoto, Kazuaki and Ha, David},
  journal={arXiv preprint arXiv:1812.01718},
  year={2018}
}

@article{krizhevsky2009learning,
  title={Learning multiple layers of features from tiny images},
  author={Krizhevsky, Alex and Hinton, Geoffrey and others},
  year={2009},
  publisher={Toronto, ON, Canada}
}

@inproceedings{briggs2012rank,
  title={Rank-loss support instance machines for MIML instance annotation},
  author={Briggs, Forrest and Fern, Xiaoli Z and Raich, Raviv},
  booktitle={Proceedings of the 18th ACM SIGKDD international conference on Knowledge discovery and data mining},
  pages={534--542},
  year={2012}
}

@inproceedings{zeng2013learning,
  title={Learning by associating ambiguously labeled images},
  author={Zeng, Zinan and Xiao, Shijie and Jia, Kui and Chan, Tsung-Han and Gao, Shenghua and Xu, Dong and Ma, Yi},
  booktitle={Proceedings of the IEEE Conference on computer vision and pattern recognition},
  pages={708--715},
  year={2013}
}

@inproceedings{guillaumin2010multiple,
  title={Multiple instance metric learning from automatically labeled bags of faces},
  author={Guillaumin, Matthieu and Verbeek, Jakob and Schmid, Cordelia},
  booktitle={European conference on computer vision},
  pages={634--647},
  year={2010},
  organization={Springer}
}

@article{xu2024variational,
  title={Variational label enhancement for instance-dependent partial label learning},
  author={Xu, Ning and Qiao, Congyu and Zhao, Yuchen and Geng, Xin and Zhang, Min-Ling},
  journal={IEEE Transactions on Pattern Analysis and Machine Intelligence},
  volume={46},
  number={12},
  pages={11298--11313},
  year={2024},
  publisher={IEEE}
}

@article{paszke2019pytorch,
  title={Pytorch: An imperative style, high-performance deep learning library},
  author={Paszke, Adam and Gross, Sam and Massa, Francisco and Lerer, Adam and Bradbury, James and Chanan, Gregory and Killeen, Trevor and Lin, Zeming and Gimelshein, Natalia and Antiga, Luca and others},
  journal={Advances in neural information processing systems},
  volume={32},
  year={2019}
}

@article{zhang2017disambiguation,
  title={Disambiguation-free partial label learning},
  author={Zhang, Min-Ling and Yu, Fei and Tang, Cai-Zhi},
  journal={IEEE Transactions on Knowledge and Data Engineering},
  volume={29},
  number={10},
  pages={2155--2167},
  year={2017},
  publisher={IEEE}
}

@inproceedings{feng2019partial,
  title={Partial label learning with self-guided retraining},
  author={Feng, Lei and An, Bo},
  booktitle={Proceedings of the AAAI conference on artificial intelligence},
  volume={33},
  number={01},
  pages={3542--3549},
  year={2019}
}

@inproceedings{wang2022partial,
  title={Partial label learning with discrimination augmentation},
  author={Wang, Wei and Zhang, Min-Ling},
  booktitle={Proceedings of the 28th ACM SIGKDD conference on knowledge discovery and data mining},
  pages={1920--1928},
  year={2022}
}

@inproceedings{gong2022partial,
  title={Partial label learning via label influence function},
  author={Gong, Xiuwen and Yuan, Dong and Bao, Wei},
  booktitle={International Conference on Machine Learning},
  pages={7665--7678},
  year={2022},
  organization={PMLR}
}

@inproceedings{wu2022revisiting,
  title={Revisiting consistency regularization for deep partial label learning},
  author={Wu, Dong-Dong and Wang, Deng-Bao and Zhang, Min-Ling},
  booktitle={International conference on machine learning},
  pages={24212--24225},
  year={2022},
  organization={PMLR}
}

@article{jia2023partial,
  title={Partial label learning with dissimilarity propagation guided candidate label shrinkage},
  author={Jia, Yuheng and Yang, Fuchao and Dong, Yongqiang},
  journal={Advances in neural information processing systems},
  volume={36},
  pages={34190--34200},
  year={2023}
}

@inproceedings{qiao2023fredis,
  title={Fredis: A fusion framework of refinement and disambiguation for unreliable partial label learning},
  author={Qiao, Congyu and Xu, Ning and Lv, Jiaqi and Ren, Yi and Geng, Xin},
  booktitle={International Conference on Machine Learning},
  pages={28321--28336},
  year={2023},
  organization={PMLR}
}

@inproceedings{wang2018cosface,
  title={Cosface: Large margin cosine loss for deep face recognition},
  author={Wang, Hao and Wang, Yitong and Zhou, Zheng and Ji, Xing and Gong, Dihong and Zhou, Jingchao and Li, Zhifeng and Liu, Wei},
  booktitle={Proceedings of the IEEE conference on computer vision and pattern recognition},
  pages={5265--5274},
  year={2018}
}

@inproceedings{wang2020understanding,
  title={Understanding contrastive representation learning through alignment and uniformity on the hypersphere},
  author={Wang, Tongzhou and Isola, Phillip},
  booktitle={International conference on machine learning},
  pages={9929--9939},
  year={2020},
  organization={PMLR}
}

@article{sra2012short,
  title={A short note on parameter approximation for von Mises-Fisher distributions: and a fast implementation of I s (x)},
  author={Sra, Suvrit},
  journal={Computational Statistics},
  volume={27},
  number={1},
  pages={177--190},
  year={2012},
  publisher={Springer}
}

@inproceedings{guo2017calibration,
  title={On calibration of modern neural networks},
  author={Guo, Chuan and Pleiss, Geoff and Sun, Yu and Weinberger, Kilian Q},
  booktitle={International conference on machine learning},
  pages={1321--1330},
  year={2017},
  organization={PMLR}
}

@article{kendall2017uncertainties,
  title={What uncertainties do we need in bayesian deep learning for computer vision?},
  author={Kendall, Alex and Gal, Yarin},
  journal={Advances in neural information processing systems},
  volume={30},
  year={2017}
}

@article{sensoy2018evidential,
  title={Evidential deep learning to quantify classification uncertainty},
  author={Sensoy, Murat and Kaplan, Lance and Kandemir, Melih},
  journal={Advances in neural information processing systems},
  volume={31},
  year={2018}
}

@article{minderer2021revisiting,
  title={Revisiting the calibration of modern neural networks},
  author={Minderer, Matthias and Djolonga, Josip and Romijnders, Rob and Hubis, Frances and Zhai, Xiaohua and Houlsby, Neil and Tran, Dustin and Lucic, Mario},
  journal={Advances in neural information processing systems},
  volume={34},
  pages={15682--15694},
  year={2021}
}

@inproceedings{kumar2018trainable,
  title={Trainable calibration measures for neural networks from kernel mean embeddings},
  author={Kumar, Aviral and Sarawagi, Sunita and Jain, Ujjwal},
  booktitle={International Conference on Machine Learning},
  pages={2805--2814},
  year={2018},
  organization={PMLR}
}

@article{fan2021partial,
  title={Partial label learning based on disambiguation correction net with graph representation},
  author={Fan, Jinfu and Yu, Yang and Wang, Zhongjie and Gu, Jinyi},
  journal={IEEE Transactions on Circuits and Systems for Video Technology},
  volume={32},
  number={8},
  pages={4953--4967},
  year={2022},
  publisher={IEEE}
}

@article{fan2022partial,
  title={Partial label learning via GANs with multiclass SVMs and information maximization},
  author={Fan, Jinfu and Wang, Zhongjie},
  journal={IEEE Transactions on Circuits and Systems for Video Technology},
  volume={32},
  number={12},
  pages={8409--8421},
  year={2022},
  publisher={IEEE}
}

@article{zhou2021multi,
  title={Multi-label image classification via category prototype compositional learning},
  author={Zhou, Fengtao and Huang, Sheng and Liu, Bo and Yang, Dan},
  journal={IEEE Transactions on Circuits and Systems for Video Technology},
  volume={32},
  number={7},
  pages={4513--4525},
  year={2022},
  publisher={IEEE}
}

@article{su2023weakly,
  title={Weakly supervised 3D point cloud segmentation via multi-prototype learning},
  author={Su, Yongyi and Xu, Xun and Jia, Kui},
  journal={IEEE Transactions on Circuits and Systems for Video Technology},
  volume={33},
  number={12},
  pages={7723--7736},
  year={2023},
  publisher={IEEE}
}

@article{wang2024class,
  title={Class activation map calibration for weakly supervised semantic segmentation},
  author={Wang, Jian and Dai, Tianhong and Zhao, Xinqiao and Garc{\'\i}a-Fern{\'a}ndez, {\'A}ngel F and Lim, Eng Gee and Xiao, Jimin},
  journal={IEEE Transactions on Circuits and Systems for Video Technology},
  volume={34},
  number={11},
  pages={11668--11681},
  year={2024},
  publisher={IEEE}
}

@article{feng2025partial,
  title={Partial Label Learning via Mutual Information Representation Learning},
  author={Feng, Jian and Huang, Linqing and Li, JiangNan and Ren, Kangrui and Fan, JinFu and Bu, QingKai and Gan, Min and Chen, C. L. Philip},
  journal={IEEE Transactions on Circuits and Systems for Video Technology},
  volume={36},
  number={3},
  pages={3709--3723},
  year={2026},
  publisher={IEEE}
}

@article{zhong2025correlation,
  title={Correlation-Induced Negative Suppression Disambiguation Loss for Partial Multi-label Image Classification},
  author={Zhong, Jingyu and Shang, Ronghua and Mao, Shasha and Ren, Jinhong and Feng, Jie},
  journal={IEEE Transactions on Circuits and Systems for Video Technology},
  volume={36},
  number={4},
  pages={4242--4258},
  year={2026},
  publisher={IEEE}
}

@inproceedings{fan2026evidential,
  title={Evidential Deep Partial Label Learning to Quantify Disambiguation Uncertainty},
  author={Fan, Jinfu and Li, Jiangnan and Zhong, Xiaohui and Ren, Kangrui and Jiang, Zhencun and Gan, Min and Gu, Tianhao and Huang, Linqing},
  booktitle={Proceedings of the IEEE/CVF Conference on Computer Vision and Pattern Recognition},
  pages={24770--24779},
  year={2026}
}

@inproceedings{3692070.3692704,
author = {Gong, Xiuwen and Bisht, Nitin and Xu, Guandong},
title = {Does label smoothing help deep partial label learning?},
year = {2024},
publisher = {JMLR.org},
booktitle = {Proceedings of the 41st International Conference on Machine Learning},
articleno = {634},
numpages = {16},
location = {Vienna, Austria},
series = {ICML'24}
}

@article{liu2026partial,
  title={Partial label learning with semi-supervised clustering disambiguation},
  author={Liu, Jun-Ying and Sun, Jian-Ping and Zhao, Ya-Hong and Jia, Bin-Bin and Zhang, Min-Ling},
  journal={Pattern Recognition},
  volume={171},
  pages={112138},
  year={2026}
}

@InProceedings{pmlr-v267-zhou25ab,
  title = 	 {Weakly-Supervised Contrastive Learning for Imprecise Class Labels},
  author =       {Zhou, Zi-Hao and Wang, Jun-Jie and Wei, Tong and Zhang, Min-Ling},
  booktitle = 	 {Proceedings of the 42nd International Conference on Machine Learning},
  pages = 	 {79328--79365},
  year = 	 {2025},
  editor = 	 {Singh, Aarti and Fazel, Maryam and Hsu, Daniel and Lacoste-Julien, Simon and Berkenkamp, Felix and Maharaj, Tegan and Wagstaff, Kiri and Zhu, Jerry},
  volume = 	 {267},
  series = 	 {Proceedings of Machine Learning Research},
  month = 	 {13--19 Jul},
  publisher =    {PMLR},
  url = 	 {https://proceedings.mlr.press/v267/zhou25ab.html}
}

@inproceedings{gong2025conformal,
  title={Conformal prediction for partial label learning},
  author={Gong, Xiuwen and Bisht, Nitin and Xu, Guandong},
  booktitle={Proceedings of the AAAI Conference on Artificial Intelligence},
  volume={39},
  number={16},
  pages={16862--16870},
  year={2025}
}

@article{Mei_Zhang_Fan_Jia_Chen_Li_2026, title={Semantic-Aware Feature Enhancement for Partial Label Learning}, volume={40}, url={https://ojs.aaai.org/index.php/AAAI/article/view/39616}, DOI={10.1609/aaai.v40i29.39616}, abstractNote={Partial label learning (PLL) aims to learn from the data where each instance is associated with a candidate label set, with only one being valid. Most existing approaches are designed to eliminate noisy labels and use the remaining reliable ones for model training, following a label-centric learning paradigm. In this paper, we propose a new PLL method called Semantic-Aware Feature Enhancement (SAFE), which tackles the problem through a novel feature-centric learning paradigm. SAFE presumes that the candidate labels are correct while the observed features are partial, and thus seeks to recover the underlying missing features. In this manner, a desired predictive model is constructed by integrating the observed and recovered features, which are responsible for predicting the true label and the remaining candidate labels, respectively. To ensure the quality of recovered features, SAFE jointly explores the intrinsic topological structures via dynamic graphs in both feature and label spaces as guidance for semantic-aware feature enhancement. Extensive experimental results on some popular datasets demonstrate the effectiveness and superiority of the proposed method over state-of-the-art PLL approaches.}, number={29}, journal={Proceedings of the AAAI Conference on Artificial Intelligence}, author={Mei, Haowei and Zhang, Chao and Fan, Wentao and Jia, Xiuyi and Chen, Chunlin and Li, Huaxiong}, year={2026}, month={Mar.}, pages={24353–24361} }

@article{shen2021spherical,
  title={Spherical Zero-Shot Learning},
  author={Shen, Jiayi and Xiao, Zehao and Zhen, Xiantong and Zhang, Lei},
  journal={IEEE Transactions on Circuits and Systems for Video Technology},
  volume={32},
  number={2},
  pages={634--645},
  year={2022},
  publisher={IEEE}
}

@article{tang2025unleashing,
  title={Unleashing the Power of Vision-Language Models for Long-Tailed Multi-Label Visual Recognition},
  author={Tang, Wei and Wang, Zuo-Zheng and Zhang, Kun and Wei, Tong and Zhang, Min-Ling},
  journal={arXiv preprint arXiv:2511.20641},
  year={2025}
}

@article{tang2026calibratable,
  title={Calibratable Disambiguation Loss for Multi-Instance Partial-Label Learning},
  author={Tang, Wei and Yang, Yin-Fang and Zhang, Weijia and Zhang, Min-Ling},
  journal={IEEE Transactions on Pattern Analysis and Machine Intelligence},
  year={2026},
  publisher={IEEE}
}

@article{tang2026context,
  title={In-context learning operates as concept subspace learning},
  author={Tang, Wei and Jiang, Xinyan and Karray, Fakhri and Hu, Lijie},
  journal={arXiv preprint arXiv:2605.18830},
  year={2026}
}

\begin{IEEEbiography}
	[{\includegraphics[width=1in,height=1.25in,clip,keepaspectratio]{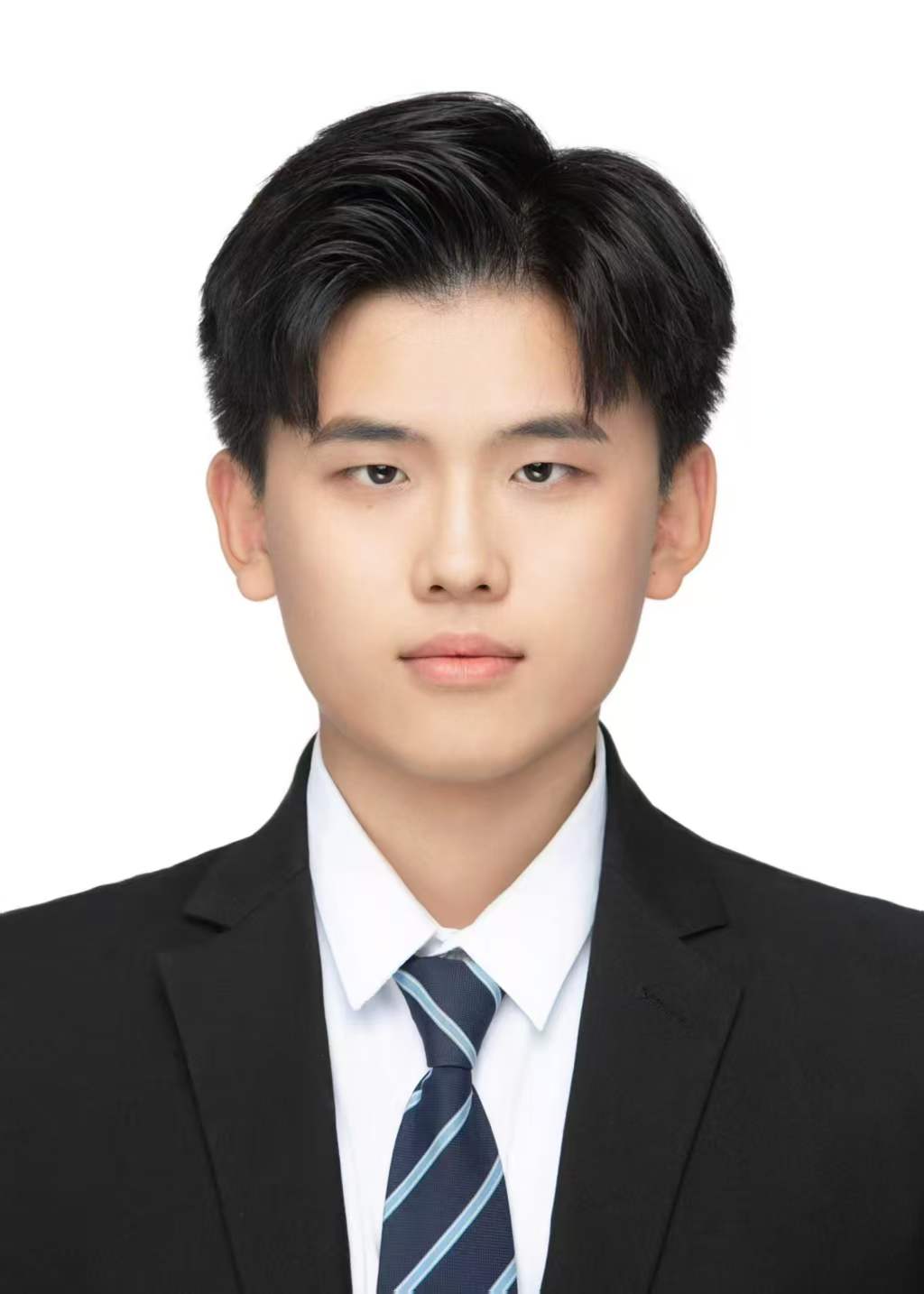}}]{Xiaowen Yan} received the B.S. degree in intelligent science and technology from Qingdao University, Qingdao, China, in 2024, where he is currently pursuing the M.S. degree in computer science and technology. His current research interests include deep learning methods related to zero-shot learning and partial label learning.
\end{IEEEbiography}

\begin{IEEEbiography}
	[{\includegraphics[width=1in,height=1.25in,clip,keepaspectratio]{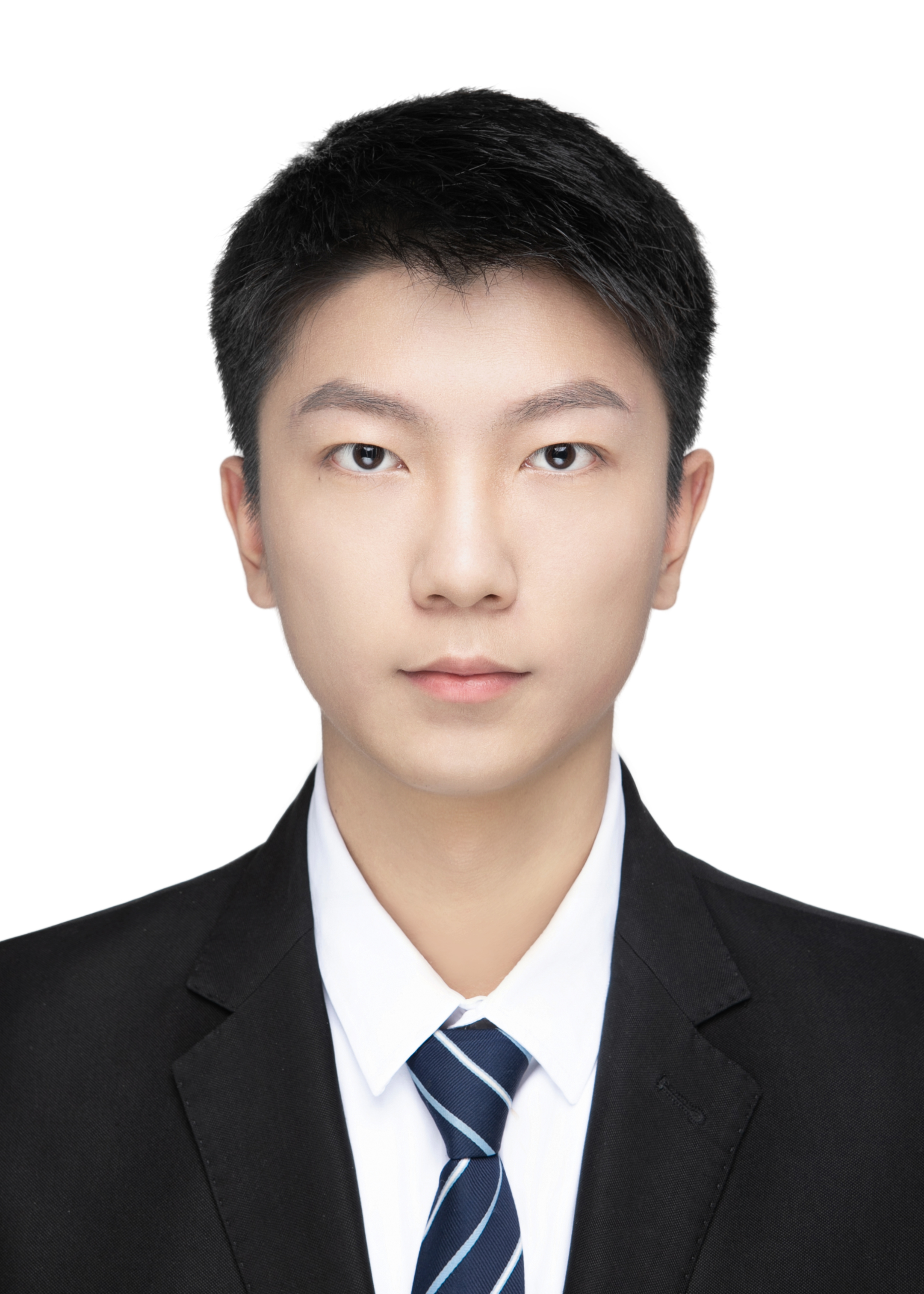}}]{Xiaohui Zhong} received the B.S. degree in software engineering from Qingdao University, Qingdao, China, in 2024, where he is currently pursuing the M.S. degree in software engineering. His current research interests include deep learning methods related to zero-shot learning and partial label learning.
\end{IEEEbiography}

\begin{IEEEbiography}
	[{\includegraphics[width=1in,height=1.25in,clip,keepaspectratio]{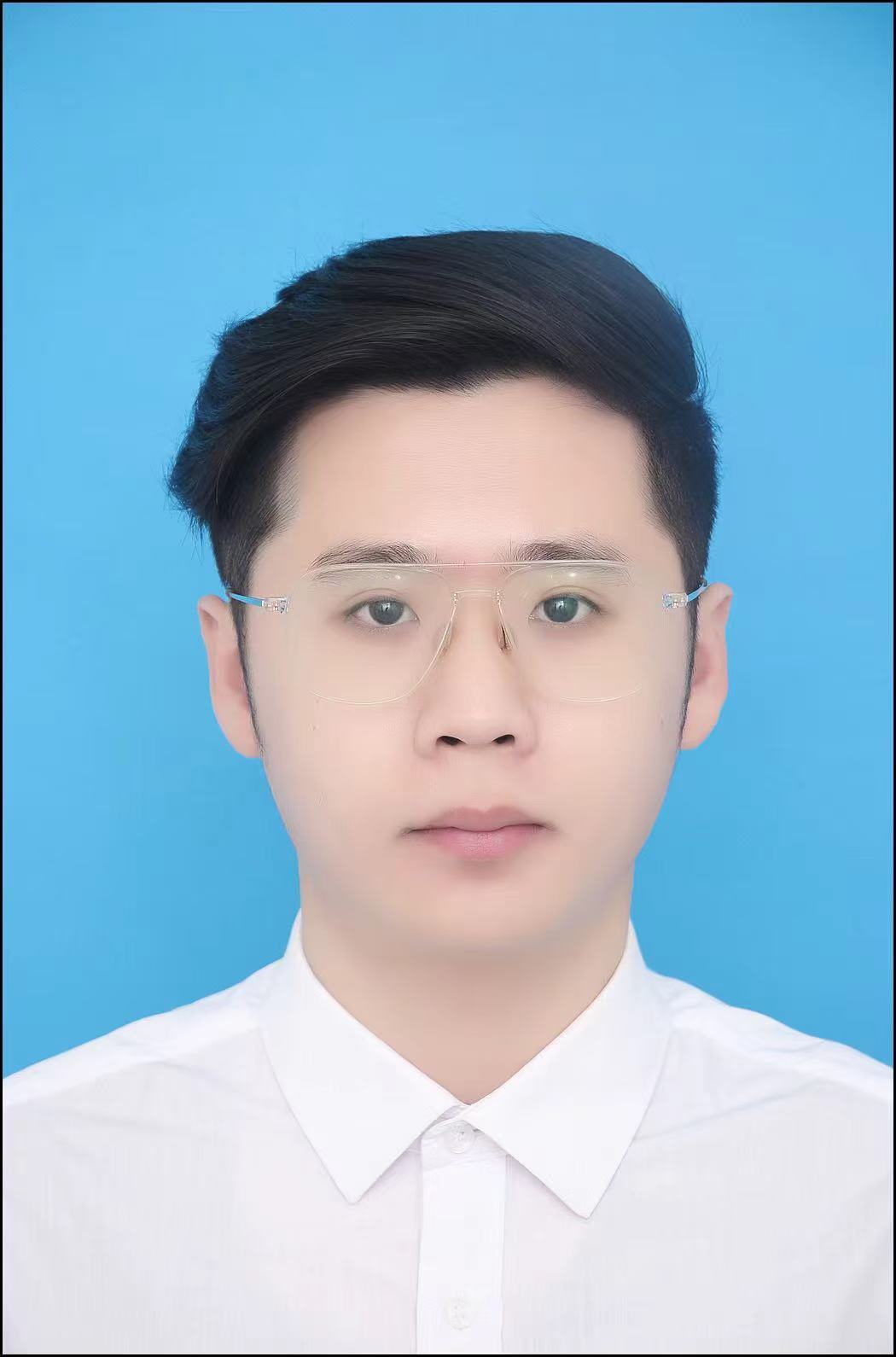}}]{Kangrui Ren} received the B.S. degree from Tongji University, China, in 2019, and M.S. degree from University of Southern California, US, in 2020. He is currently pursuing the Ph.D. degree in electronic and information engineering with Tongji University, Shanghai. His current research interests include game theory and machine learning, especially in multi-agent deep reinforcement learning.
\end{IEEEbiography}

\begin{IEEEbiography}
	[{\includegraphics[width=1in,height=1.25in,clip,keepaspectratio]{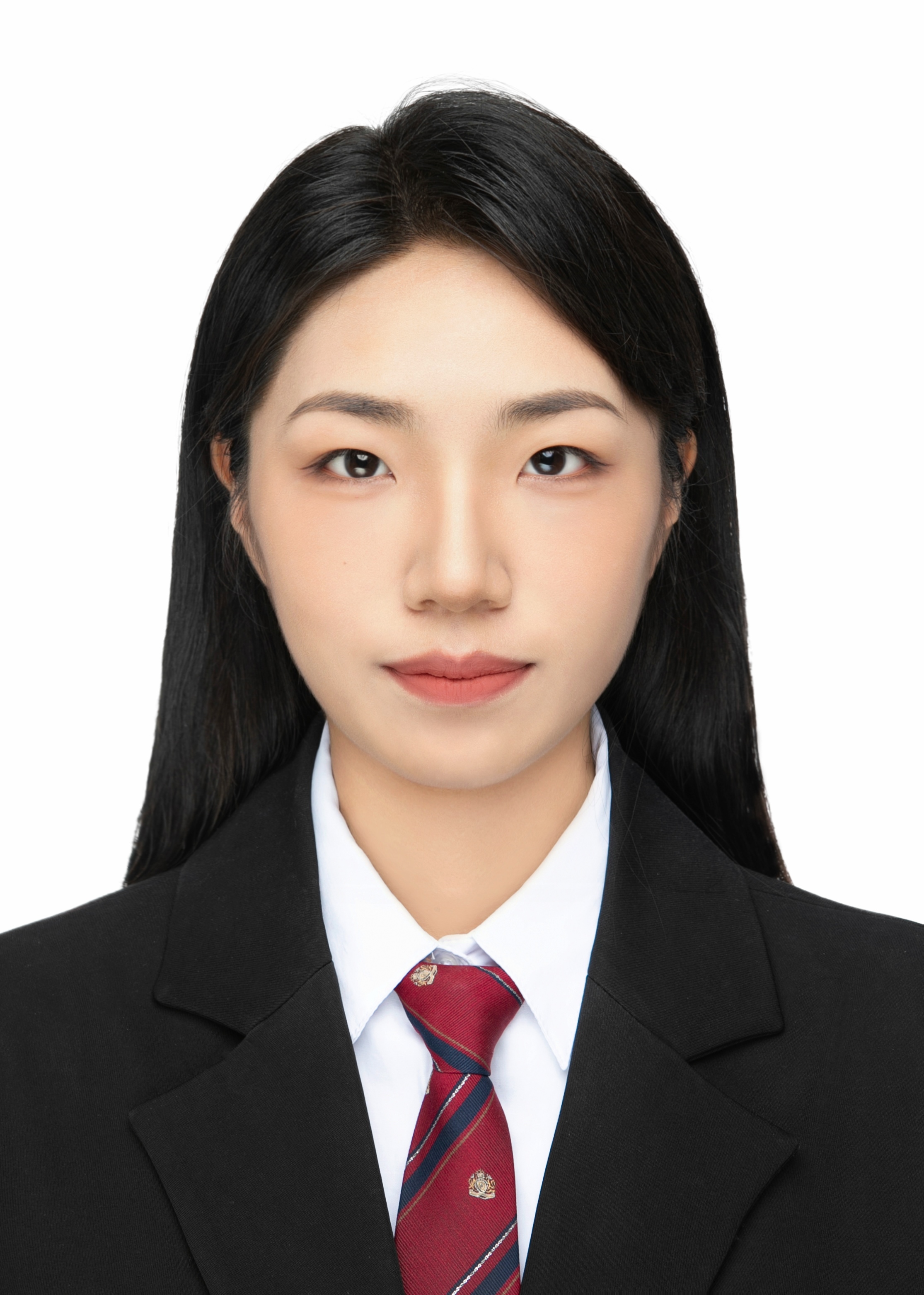}}]{Jiangnan Li} received the B.S. degree in software engineering from Qingdao University, Qingdao, China, in 2024, where she is currently pursuing the M.S. degree in software engineering. Her current research interests include deep learning methods related to zero-shot learning and partial label learning.
\end{IEEEbiography}

\begin{IEEEbiography}
	[{\includegraphics[width=1in,height=1.25in,clip,keepaspectratio]{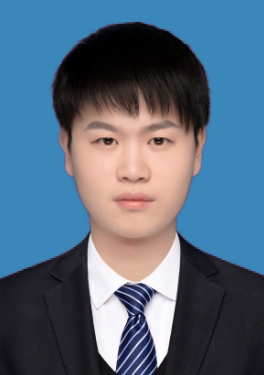}}]{Linqing Huang} is an assistant professor in the School of Computer Science at Shanghai Jiao Tong University (SJTU). He was the visiting scholar in the School of Computing (SoC) at National University of Singapore (NUS) from July 2022 to July 2023. His research interests mainly focus on pattern classification, machine learning, deep learning, especially on cross-domain and low-quality data mining.
\end{IEEEbiography}

\begin{IEEEbiography}
	[{\includegraphics[width=1in,height=1.25in,clip,keepaspectratio]{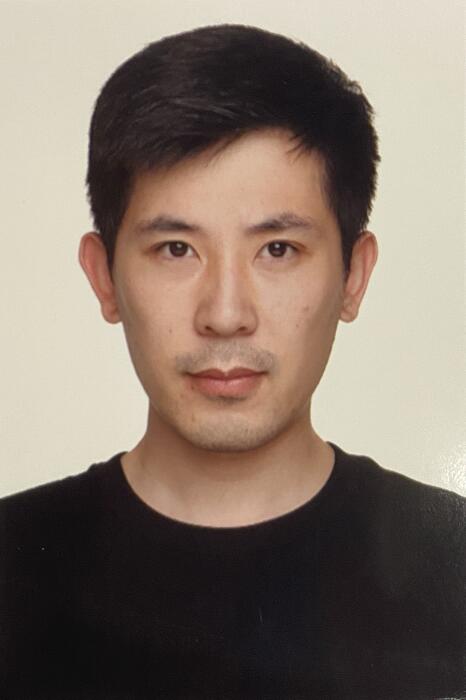}}]{Jinfu Fan} received the Ph.D. degree in control theory and control engineering from Tongji University, Shanghai, China. He is currently an associate professor with the College of Computer Science and Technology, Qingdao University, China. His current research interests include machine learning, computer vision, graph neural networks, and learning from partially labeled data.
\end{IEEEbiography}

\begin{IEEEbiography}
	[{\includegraphics[width=1in,height=1.25in,clip,keepaspectratio]{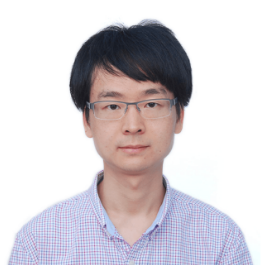}}]{Min Gan} (Senior Member, IEEE) received the B.S. degree in Computer Science and Engineering from Hubei University of Technology, Wuhan, China, in 2004, and the Ph.D. degree in Control Science and Engineering from Central South University, Changsha, China, in 2010. His current research interests include machine learning, inverse problems, and image processing.
\end{IEEEbiography}

\begin{IEEEbiography}
	[{\includegraphics[width=1in,height=1.25in,clip,keepaspectratio]{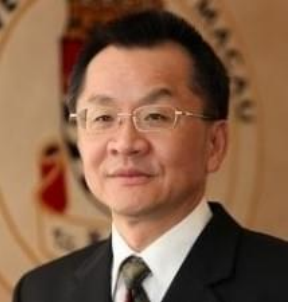}}]{C. L. Philip Chen} (Fellow, IEEE) is the Chair Professor and Dean of the College of Computer Science and Engineering, South China University of Technology. Being a Program Evaluator of the Accreditation Board of Engineering and Technology Education (ABET) in the U.S., for computer engineering, electrical engineering, and software engineering programs, he successfully architects the University of Macau's Engineering and Computer Science programs receiving accreditations from Washington/Seoul Accord through Hong Kong Institute of Engineers (HKIE), of which is considered as his utmost contribution in engineering/computer Science education for Macau as the former Dean of the Faculty of Science and Technology. Prof. Chen is a Fellow of IEEE, AAAS, IAPR, CAA, and HKIE; a member of Academia Europaea (AE), European Academy of Sciences and Arts (EASA), and International Academy of Systems and Cybernetics Science (IASCYS). He received IEEE Norbert Wiener Award in 2018 for his contribution in systems and cybernetics, and machine learning. He is also a Highly Cited Researcher by Clarivate Analytics in 2018 and 2021.
\end{IEEEbiography}

\vfill

\end{document}